\documentclass[10pt,twocolumn,letterpaper]{article}

\usepackage[pagenumbers]{cvpr} 

\usepackage[T1]{fontenc}
\usepackage{tgtermes}
\usepackage{tgheros}
\usepackage{tgcursor}

\usepackage{multirow}
\usepackage{xspace}
\newcommand{\ours}{Ours\xspace}
\newcommand{\bench}{VFX-Bench\xspace}

\definecolor{cvprblue}{rgb}{0.21,0.49,0.74}
\usepackage[pagebackref,breaklinks,colorlinks,allcolors=cvprblue]{hyperref}

\def\confName{CVPR}
\def\confYear{2027}

\title{3AGameFactory-VFX: Recovering Executable Effect Trees from Text and Video}

\author{
Dongge Yu$^{1}$ \quad Yuran Wang$^{1}$ \quad Bohan Zeng$^{1\dagger}$ \quad Kaixin Zhu$^{2}$ \quad Sheng Zhang$^{1}$ \quad Yifan Yang$^{3}$\\
Zhou Liu$^{1}$ \quad Daili Hua$^{1}$ \quad Yifan Dai$^{4}$ \quad Bozhou Li$^{1}$ \quad Zihao Wu$^{1}$\\
Chengzhuo Tong$^{1}$ \quad Kai Zeng$^{1}$ \quad Ruichuan An$^{1}$ \quad Xinlong Chen$^{5}$ \quad Yang Shi$^{1}$\\
Yue Ding$^{5}$ \quad Yiyan Ji$^{6}$ \quad Heng Chang$^{7}$ \quad Yuanxing Zhang$^{8}$ \quad Wentao Zhang$^{1\ddagger}$\\[2pt]
{\normalsize $^{1}$Peking University\hspace{0.9em}$^{2}$Nanyang Technological University\hspace{0.9em}$^{3}$Northeastern University\hspace{0.9em}$^{4}$Shanghai Jiao Tong University}\\
{\normalsize $^{5}$Institute of Automation, Chinese Academy of Sciences\hspace{0.9em}$^{6}$Nanjing University\hspace{0.9em}$^{7}$Unity China\hspace{0.9em}$^{8}$Kuaishou Technology}\\
{\normalsize $^{\dagger}$Project leader\hspace{0.9em}$^{\ddagger}$Corresponding author}\\[2pt]
{\tt\normalsize davidyu@stu.pku.edu.cn, wentao.zhang@pku.edu.cn}\\
{\tt\normalsize Code: \url{https://github.com/OpenDCAI/GameFactory-3A}}
}

\makeatletter
\let\OriginalMakeTitle\@maketitle
\renewcommand{\@maketitle}{%
    \OriginalMakeTitle
    \begin{center}
        \includegraphics[width=0.92\textwidth]{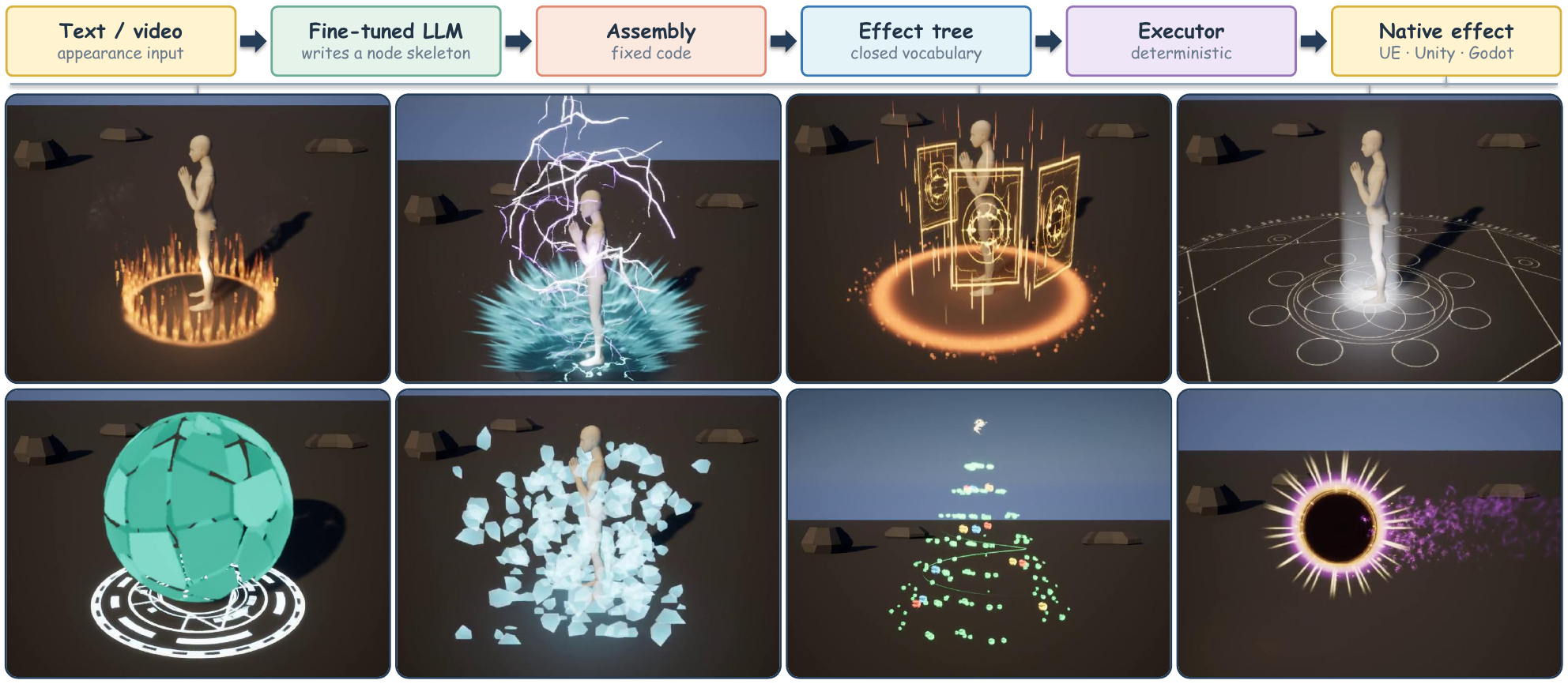}\par
        \vspace{0.5em}
        \refstepcounter{figure}\label{fig:teaser}
        \parbox{\textwidth}{\small Figure~\thefigure. \textbf{Overview.} Top: from a text description and, optionally, a reference video, a fine-tuned LLM writes a node skeleton, fixed code completes it into an effect tree, and a deterministic executor compiles the tree into a native effect in the engine. Bottom: effects specified as effect trees and rendered in UE by the executor.}
    \end{center}
    \vspace{0.5em}
}
\makeatother

\begin{document}
\maketitle
\begin{abstract}
Generative models now produce convincing 3D assets and 4D dynamics, yet the real-time visual effects (VFX) used throughout games and film remain challenging. Video generators output pixels that cannot be edited, and large language models (LLMs) that write engine code face a vast interface in which errors often pass silently. To make effect generation executable and learnable, we cast it as an inverse problem: given a text description and, optionally, frames sampled from a reference video, recover an \emph{effect tree}, a closed-vocabulary program that a deterministic executor compiles into a native effect in Unreal Engine, Unity, or Godot. Because the tree is a supervised target, a render-in-the-loop data engine can recombine a small set of tutorial effects into a large corpus of paired trees, videos, and descriptions, on which we fine-tune an open LLM to write trees under a grammar constraint. We further introduce \bench, a benchmark that judges only the rendered video against per-prompt checklists, so that tree-writing models, coding agents, and retrieval are compared on the same footing. Every output of our model compiled and rendered in UE, and fine-tuning recovers several times more of the elements in held-out effects than the untuned backbone. Frontier agents that write effect trees match their own native agents or even exceed them, in about a quarter of the model time, and deliver every prompt, while our small model still trails such agents by a wide margin.
\end{abstract}

\section{Introduction}
\label{sec:intro}

A fireball that leaves a scorched crater, a shield dome that ripples when it is hit: effects like these fill games and film, and almost every one of them is built by hand. An effect is neither a mesh nor a video clip. It is a procedural composition of particle emitters~\cite{reeves1983particle}, meshes, materials, timing curves, and screen post-processing that must run inside a game engine in real time, \eg, in UE Niagara~\cite{epic2026niagara} or Unity VFX Graph~\cite{unity2026vfxgraph}, and stay adjustable by artists. Generative models have advanced quickly on 3D assets~\cite{poole2023dreamfusion,zhang2024clay,xiang2025structured,zhao2025hunyuan3d} and 4D dynamics~\cite{ren2024dreamgaussian4d,ren2024l4gm,xie2025sv4d}, but far less on effects.

Existing approaches each cover part of what an artist needs (\cref{tab:compare}). Effect video generation~\cite{liu2025vfxcreator,mao2026omnieffects,li2025vfxmaster,li2025iceffect,yang2026effectmaker,ma2026easyvfx}, built on video foundation models~\cite{yang2025cogvideox,kong2024hunyuanvideo,wan2025wan}, produces appealing frames, but the result is pixels that cannot be edited, imported into an engine, or re-rendered from another camera. Asking an LLM to write engine code does yield a native, editable effect, yet the engine interface is large, and code that compiles may still render nothing. LLM-driven authoring systems such as ParticleGen~\cite{zhuge2026particlegen} and SpeLL~\cite{oh2026spell} narrow this interface by having a frontier model plan or retrieve structured components. However, both prompt a frozen general-purpose model and take text only, so their attempts do not accumulate into training data and a reference video cannot be used.

\begin{table}[t]
  \caption{\textbf{What existing approaches provide.} Columns: editable output, runs in a real-time engine, more than one engine, text and video conditions, yields training data, and automatic evaluation against external systems ($\triangle$: user study only). Ours covers all six.}
  \label{tab:compare}
  \centering
  \small
  \setlength{\tabcolsep}{2.5pt}
  \resizebox{\linewidth}{!}{\begin{tabular}{@{}lcccccc@{}}
    \toprule
    Method & Editable & In engine & Multi-eng. & Text+video & Trainable & Auto eval. \\
    \midrule
    Effect video gen.~\cite{liu2025vfxcreator,yang2026effectmaker} & \texttimes & \texttimes & \texttimes & \checkmark & \checkmark & \checkmark \\
    ParticleGen~\cite{zhuge2026particlegen} & \checkmark & \checkmark & \texttimes & \texttimes & \texttimes & \texttimes \\
    SpeLL~\cite{oh2026spell} & \checkmark & \checkmark & \texttimes & \texttimes & \texttimes & $\triangle$ \\
    VLMaterial~\cite{li2025vlmaterial} & \checkmark & \texttimes & \texttimes & \texttimes & \checkmark & \checkmark \\
    \ours & \checkmark & \checkmark & \checkmark & \checkmark & \checkmark & \checkmark \\
    \bottomrule
  \end{tabular}}
\end{table}

This leads to the question we study: can effect generation be learned rather than prompted? Our key observation is that, although engine interfaces are vast, the effects people actually build occupy a small and structured space. Tutorials keep returning to a limited set of forms, such as shells, slashes, tornadoes, and magic circles, combined with a few attachments and parameter edits. We therefore represent an effect as an \emph{effect tree} (\cref{fig:teaser}). The root holds global properties, each element carries a role, a temporal envelope, a spawn pattern, a motion, and an appearance carrier, and the leaves are engine primitives and asset references drawn from a closed vocabulary. A deterministic executor per engine compiles the tree into a native effect and reports every field it could not realize.

This representation turns effect generation into an inverse problem with a supervised target. Trees can be recombined, rendered, and described at scale by a data engine, and an open LLM can be fine-tuned on the result. To measure progress without favoring our own representation, \bench judges only the rendered video.

Two findings follow. First, the representation is expressive and efficient for frontier models that have never seen it: writing effect trees, frontier agents match their own native agents or even exceed them, in about a quarter of the model time and with every prompt delivered (\cref{sec:exp_repr}). Second, the structure of the tree is learnable: fine-tuning raises a 9B model from 0.15 to 0.67 element F1 on held-out effects, although on \bench its videos remain far below frontier agents (\cref{sec:exp_bench}).

Our contributions are as follows:
\begin{itemize}
  \item We formulate real-time effect generation as recovering an executable effect tree, and build a closed-vocabulary representation with deterministic executors for three engines that report every field they cannot realize.
  \item We build a render-in-the-loop data engine that scales a few hundred tutorial effects into a large corpus of paired trees, videos, and descriptions, together with \bench, a video-only benchmark with frozen per-prompt checklists.
  \item We fine-tune an open LLM to write effect trees and compare it with frontier agents, native agent products, and retrieval on \bench, showing that the representation is efficient for frontier models and that its structure is learnable by a small one.
\end{itemize}

\section{Related Work}
\label{sec:related}

\paragraph{Effect generation.}
Effect video generators~\cite{liu2025vfxcreator,mao2026omnieffects,li2025vfxmaster,li2025iceffect,jones2026tuning,yang2026effectmaker,ma2026easyvfx} keep growing in scale and visual quality, and their output is video. Closer to ours, two systems produce editable engine effects by prompting a frontier model. ParticleGen~\cite{zhuge2026particlegen} has agents plan Niagara particle emitters as structured data and revise them against renders, and SpeLL~\cite{oh2026spell} retrieves components from a library of Unity effects and has an LLM arrange them in space and time. KinemaFX~\cite{zhang2025kinemafx} and Elemental Alchemist~\cite{monteiro2026elemental} help artists retrieve and adjust particle effects. However, these systems do not train a model, take text only, and are evaluated by user studies rather than a shared automatic benchmark. Our effect-tree tracks in \cref{tab:bench} follow their recipe on our representation, and we add a supervised target, a video condition, and cross-engine executors (\cref{sec:supp_related}).

\paragraph{Programs from observations and LLMs in 3D software.}
Recovering an executable program from an observation has been studied for shape programs~\cite{sharma2018csgnet,jones2020shapeassembly,ellis2018learning,kapur2025diffusion}, material node graphs~\cite{shi2020match,guerrero2022matformer,li2025vlmaterial,gupta2026reflecting}, procedural geometry and scenes~\cite{raistrick2023infinite,raistrick2026procfunc,gao20263dcodebench,tang2025unrealllm,zheng2026voxelcodebench}, and vector graphics and animation~\cite{wu2023iconshop,rodriguez2025starvector,yang2025omnisvg,chen2026lottiegpt,yang2026omnilottie}. A parallel line has LLMs operate 3D software directly, writing Blender programs to build scenes, tune materials, or add effects~\cite{sun20233dgpt,hu2024scenecraft,huang2024blenderalchemy,hsu2025autovfx,lu2025ll3m,yin2026viga}, driving a game engine through tool calls~\cite{he2026cutscene}, or generating whole games in UE~\cite{yin2026autoue}, with BlenderGym~\cite{gu2025blendergym} and CraftBench-UE~\cite{wu2026craftbenchue} as benchmarks. Mage~\cite{liu2026mage} observes that LLM-generated Unity code which compiles is often structurally empty. Despite these advances, real-time effects, which add time and multi-element relations, have no learned program representation, and our executors report every unrealized field explicitly.

\paragraph{Evaluating generated video.}
Benchmarks for general video generation~\cite{huang2024vbench,zheng2025vbench2}, the occurrence scores reported by effect generators~\cite{mao2026omnieffects,li2025vfxmaster}, and VEFX-Bench~\cite{gao2026vefxbench} for video editing all judge a rendered video, as \bench does (\cref{tab:benchcmp,sec:supp_related}). Their protocols do not transfer to our task: most scores need a source video or a reference effect, and one score per aspect does not say which part of an effect is missing. \bench therefore follows question-based judging~\cite{hu2023tifa,cho2024davidsonian,lin2024evaluating,zheng2023judging,he2024videoscore} with atomic items written for each prompt, and it reports executability separately.

\section{Task and Representation}
\label{sec:task}

Real-time effects have not been studied as a generation target in the way meshes and motion have. We therefore first define the task, then the representation, and finally the executors that give the representation its meaning.

\subsection{Task definition}
\label{sec:task_def}
Let $c = (d, V)$ denote the condition, where $d$ is a text description of the effect's appearance and $V = (v_1, \dots, v_8)$ is an optional sequence of eight frames sampled evenly, in temporal order, from a reference video. We call the setting with $d$ alone \emph{text} and the setting with frames \emph{both}. The output is an effect tree $T$. For a target engine $e$, a deterministic executor
\begin{equation}
  (x, \rho) = R_e(T)
  \label{eq:executor}
\end{equation}
compiles $T$ into a native effect, renders a video $x$, and returns a report $\rho$. Here, $\rho$ lists the fields of $T$ that the engine could not realize. The task is to learn a model $f_\theta$ such that the video rendered from $\hat{T} = f_\theta(c)$ shows the effect described by $c$. Main experiments render three-second clips in UE on a fixed stage. We evaluate the rendered video on \bench (\cref{sec:bench}) and the structure on held-out trees (\cref{sec:exp_setup}).

\paragraph{Effect categories.}
\label{sec:taxonomy}
Following how engines organize effects~\cite{epic2026niagara,unity2026vfxgraph}, we group them by carrier: particles~\cite{reeves1983particle}, meshes, simulated fluids~\cite{stam1999stable}, compositions, and screen post-processing (\cref{fig:taxonomy}); effects attached to a character's body form a separate slice.

\subsection{Effect tree}
\label{sec:tree}

\begin{figure*}[t]
  \centering
  \includegraphics[width=0.92\textwidth]{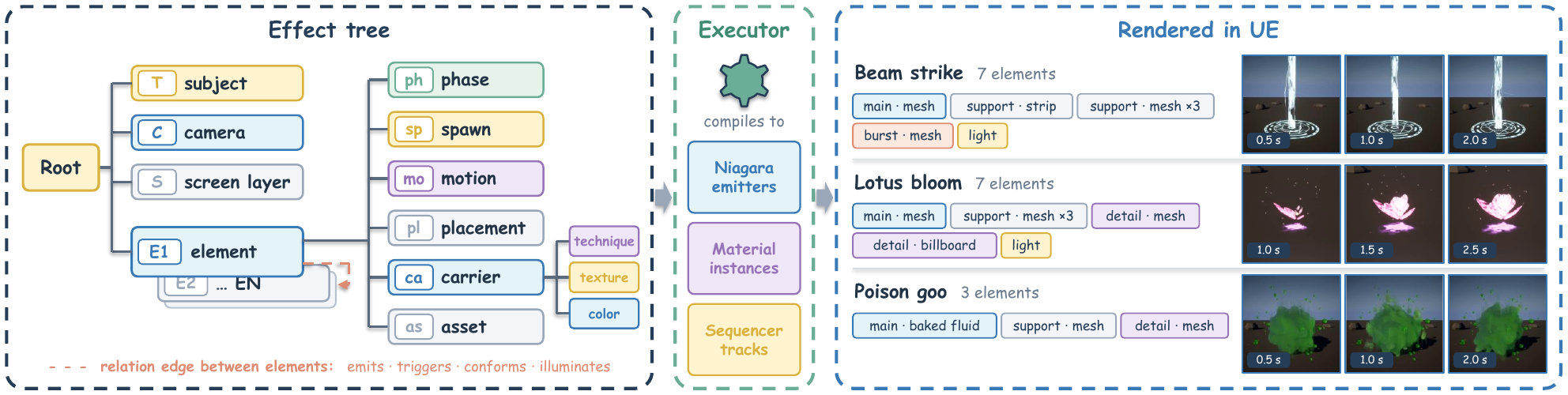}
  \caption{\textbf{Effect tree and executor.} Left: a simplified view of the structure shared by every effect, four levels deep (full schema in \cref{sec:supp_schema}). The root holds the subject, the camera, an optional screen layer, and the elements; each element holds phase, spawn, motion, placement, carrier, and asset nodes, and the carrier holds its techniques, texture class, and color. Dashed edges are typed relations between elements. Middle: the executor compiles a tree into native engine objects. Right: three trees from our dataset rendered in UE at three moments, each listed with the role and carrier of its elements.}
  \label{fig:tree}
\end{figure*}

The root of an effect tree $T$ holds global properties $g$, such as the overall form and the camera. Its children are $N$ elements $E_1, \dots, E_N$, each one visible part of the effect, and typed relations $\mathcal{R}$ link pairs of elements (such as spawning, attachment, triggering, and illumination). Each element $E_i$ has child nodes for its role $r_i$, temporal envelope $\tau_i$, spawn pattern $s_i$, motion $m_i$, and appearance carrier $a_i$ (\cref{fig:tree}, left). Every categorical field takes its value from a closed vocabulary of 48 enumerations, and numeric fields use meters and seconds tied to the stage scale (\cref{sec:supp_schema}).

The envelope makes timing explicit. It is written as $\tau_i = (t_i, d_i^{\mathrm{a}}, d_i^{\mathrm{c}}, d_i^{\mathrm{s}}, d_i^{\mathrm{d}})$: a start time followed by the durations of the appearance, climax, sustain, and dissipation phases. The executor turns it into an intensity curve
\begin{equation}
  w_i(t) =
  \begin{cases}
    \gamma_i\bigl(\tfrac{t - t_i}{d_i^{\mathrm{a}}}\bigr), & t_i \le t < t_i + d_i^{\mathrm{a}},\\[2pt]
    1, & t_i + d_i^{\mathrm{a}} \le t < t_i^{\mathrm{e}} - d_i^{\mathrm{d}},\\[2pt]
    \gamma_i\bigl(\tfrac{t_i^{\mathrm{e}} - t}{d_i^{\mathrm{d}}}\bigr), & t_i^{\mathrm{e}} - d_i^{\mathrm{d}} \le t < t_i^{\mathrm{e}},\\[2pt]
    0, & \text{otherwise}.
  \end{cases}
  \label{eq:envelope}
\end{equation}
Here, $t_i^{\mathrm{e}} = t_i + d_i^{\mathrm{a}} + d_i^{\mathrm{c}} + d_i^{\mathrm{s}} + d_i^{\mathrm{d}}$ is the end time and $\gamma_i$ is the easing curve named by the envelope. The curve $w_i(t)$ drives the emission and the fade of the element, so the same few numbers control an effect's rhythm in every engine.

Assets are referenced by class, attributes, and index instead of by file path, and the executor resolves them against an asset library (\cref{sec:supp_schema}). A new asset registered under an existing class is thus available to every tree.

\subsection{Deterministic executors}
\label{sec:executor}
Each engine has a fixed program that implements $R_e$ in \cref{eq:executor}: it compiles a tree into the engine's native objects, namely particle systems, material instances, and timeline tracks. After compilation it writes the values that actually took effect back into the report, and it records any unsupported or ignored field as a \emph{degradation}, so a field that silently has no effect is always visible in $\rho$.

\section{Data Engine and VFX-Bench}
\label{sec:data_bench}

Learning $f_\theta$ needs paired trees, videos, and descriptions, and evaluating it needs a test that does not depend on our representation.

\subsection{Data engine}
\label{sec:engine}

\begin{figure}[t]
  \centering
  \includegraphics[width=\linewidth]{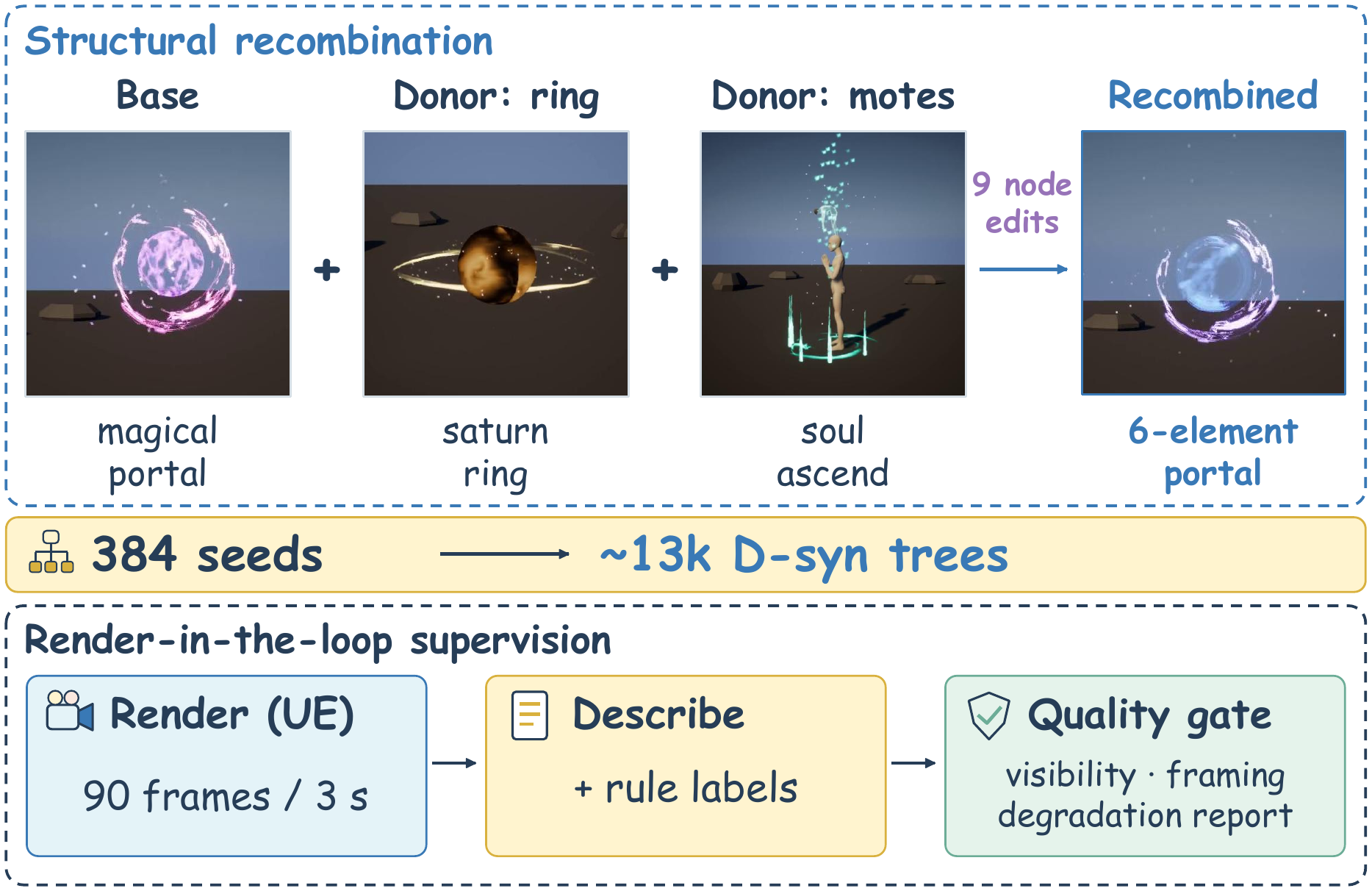}
  \caption{\textbf{Render-in-the-loop data engine.} Recombination takes one seed as the base and borrows parts from others (here a Saturn ring and rising motes); 9 node edits yield a 6-element portal. Every tree is rendered in UE, described, rule-labeled, and quality-gated.}
  \label{fig:engine}
\end{figure}

By a data engine we mean a pipeline in which every generated tree is rendered by the executor before it is admitted, so that each tree comes with a video, a description, and a report (\cref{fig:engine}).

\paragraph{Seed trees.}
We start from 384 seed trees that reproduce effects from a tutorial archive and are tuned by hand. Their numeric values are measured from the tutorials' project files (\cref{sec:supp_engine}), and parameter-perturbed variants are added for training.

\paragraph{Structural recombination.}
To scale beyond the seeds, we recombine them. A recombined tree takes one seed family as its base, borrows parts from donor families, and applies node edits; a fire tornado, for example, is a tornado base with a fire attachment. The sampler keeps a recognizable main part in every tree and follows the element-count distribution of the seeds, since shorter trees teach the model to omit elements. After rendering, a quality gate checks the degradation report, the visibility of the main part, and the framing, and discards failures.

\paragraph{Descriptions and labels.}
Each admitted tree receives an appearance-only description written from a contact sheet of its render, and discrete labels for pose, size, position, and identity computed from the tree by rules.

\paragraph{Splits.}
Twenty-three core seed families and five composite trees built on them are reserved for testing, together with every generated tree whose base or donor belongs to these families. Of these held-out trees, 315 are also rendered and described, which we call the rendered hold-out. The final model is trained on 14{,}064 trees (\cref{sec:supp_engine}).

\begin{table}[t]
  \caption{\textbf{Data and benchmark statistics.} P / M / F / C is the share of particle, mesh, fluid, and composition effects, Attach.\ the share of effects attached to a body, and Desc.\ len.\ the median description length in Chinese characters. Column definitions and the accounting of the training set are in \cref{sec:supp_engine}.}
  \label{tab:stats}
  \centering
  \small
  \setlength{\tabcolsep}{3pt}
  \resizebox{\linewidth}{!}{\begin{tabular}{@{}lccccc@{}}
    \toprule
     & Count & Elem./tree & P / M / F / C (\%) & Attach. & Desc. len. \\
    \midrule
    D0 & 384 & 6.0 & 13 / 9 / 2 / 77 & 12.5\% & 130 \\
    D-syn & 12{,}974 & 4.5 & 17 / 11 / 10 / 63 & 21\% & 127 \\
    Rendered hold-out & 315 & 4.7 & 10 / 15 / 23 / 52 & 23\% & 136 \\
    \bench & 486 & -- & 21 / 35 / 7 / 29 (+8 post) & 5.6\% & 106 / 60 \\
    \bottomrule
  \end{tabular}}
\end{table}

\subsection{VFX-Bench}
\label{sec:bench}

\begin{table}[t]
  \caption{\textbf{\bench and existing evaluations of effect videos.} What is scored: whether the requested effect is present, its parts, timing, motion, appearance, and unrequested content. How: items written for each prompt, scores that need only the text request and the output video, and a reported delivery rate. $\triangle$: partly. \bench covers all nine.}
  \label{tab:benchcmp}
  \centering
  \small
  \setlength{\tabcolsep}{2.5pt}
  \resizebox{\linewidth}{!}{\begin{tabular}{@{}lccccccccc@{}}
    \toprule
    \multirow{2}{*}{Evaluation} & \multicolumn{6}{c}{What is scored} & \multicolumn{3}{c}{How} \\
    \cmidrule(lr){2-7}\cmidrule(l){8-10}
     & Present & Parts & Timing & Motion & Look & Excl. & Items & Text & Exec. \\
    \midrule
    VBench~\cite{huang2024vbench} & $\triangle$ & $\triangle$ & \texttimes & \checkmark & \checkmark & \texttimes & $\triangle$ & \checkmark & \texttimes \\
    VBench-2.0~\cite{zheng2025vbench2} & $\triangle$ & $\triangle$ & \checkmark & \checkmark & $\triangle$ & $\triangle$ & $\triangle$ & \checkmark & \texttimes \\
    VFX Creator~\cite{liu2025vfxcreator} & $\triangle$ & \texttimes & \checkmark & \checkmark & $\triangle$ & \texttimes & \texttimes & \texttimes & \texttimes \\
    Omni-Effects~\cite{mao2026omnieffects} & \checkmark & \texttimes & \texttimes & \checkmark & $\triangle$ & \checkmark & \texttimes & $\triangle$ & \texttimes \\
    VFXMaster~\cite{li2025vfxmaster} & \checkmark & \texttimes & \texttimes & \checkmark & $\triangle$ & \checkmark & \texttimes & \texttimes & \texttimes \\
    VEFX-Bench~\cite{gao2026vefxbench} & \checkmark & $\triangle$ & \texttimes & $\triangle$ & \checkmark & \checkmark & \texttimes & \texttimes & $\triangle$ \\
    \bench (ours) & \checkmark & \checkmark & \checkmark & \checkmark & \checkmark & \checkmark & \checkmark & \checkmark & \checkmark \\
    \bottomrule
  \end{tabular}}
\end{table}

\paragraph{Design principles.}
Held-out trees test whether a model recovers our structure; \bench instead tests whether a system makes the effect a user asked for (\cref{tab:benchcmp}). First, it scores video only, as effect-video benchmarks do (\cref{sec:related}): every system delivers a three-second clip on the same stage, so any system that outputs a video can take part. Second, authoring is separated from judging: checklists are drafted by a model, reviewed by a person, and frozen, and the model family that drafted them does not judge them. Third, prompts are independent of our method: they are neither derived from nor filtered by our trees, assets, or vocabulary.

\paragraph{Prompts and checklists.}
\bench contains 486 Chinese prompts over the five categories of \cref{sec:task_def}, and each prompt comes with a frozen checklist of about twelve atomic items on which parts appear, on their timing, position, scale, color, and form, and on whether anything unrequested is added. Because frontier agents are costly to run, the main comparison uses a 144-prompt subset that we call the \emph{small set}; 12 of its prompts combine several effects, and all 144 are scored. For the \emph{both} setting, the reference video of each prompt is generated from the prompt text by a video model (\cref{sec:supp_bench}).

\paragraph{Judges and metric.}
Two vision-language models from different vendors, qwen3.6-plus and MiniMax-M3, judge every video. A judge first describes the frames without seeing the prompt and only then marks the checklist, which avoids crediting near-empty videos. Let $Q$ be the set of prompts and $I_q$ the checklist of prompt $q$. The checklist accuracy of a system is
\begin{equation}
  \mathrm{Acc} = \frac{1}{|Q|} \sum_{q \in Q} \delta_q \cdot \frac{1}{|I_q|} \sum_{i \in I_q} y_{q,i}.
  \label{eq:acc}
\end{equation}
Here, $\delta_q \in \{0, 1\}$ indicates whether the system delivered a video for $q$, and $y_{q,i}$ is a judge's binary mark for item $i$; we compute $\mathrm{Acc}$ for each judge and report the mean of the two. A judge who does not find the requested subject gives the video zero (\cref{sec:supp_bench}). An undelivered prompt counts as zero, and we report the delivery rate $\frac{1}{|Q|}\sum_q \delta_q$ next to it as \emph{executability}.

\paragraph{Judge reliability.}
The two judges rank the systems of \cref{tab:bench} almost identically (Spearman 0.96 over the 15 \emph{text} rows that deliver a video) but disagree on individual videos, so we do not interpret differences below 0.05. In a human check on 40 prompts, the person agrees with the judges about as well as the judges agree with each other, and both place \ours last, far below the agents; the judges are stricter than the person (\cref{sec:supp_bench}). Reference videos come from a MiniMax model, so we compare systems only within a setting.

\section{Method}
\label{sec:method}

An untuned open model writes almost no usable tree: it lacks knowledge of what a field produces on screen and priors about which parts occur together. We instead learn both from the data engine. The pipeline has three steps (\cref{fig:teaser}, top): an LLM writes a compact \emph{node skeleton} of the tree under a grammar constraint, a small classifier adds the screen layer, and deterministic assembly completes the skeleton into a full tree.

\subsection{Target: the node skeleton}
\label{sec:skeleton}
A full tree has hundreds of fields, and most of them, such as emitter curves and material constants, are shared by similar elements. We therefore define a projection $S = P(T)$ and an assembly $\hat{T} = A(\hat{S}; \mathcal{D})$, where the skeleton $S$ keeps the decisions that distinguish one effect from another and the assembly $A$ restores the remaining fields from the training set $\mathcal{D}$. The skeleton contains the global form and camera, one block per element with its role, carrier, timing, appearance, spawn pattern, motion, placement, and size in meters, and an optional screen layer (\cref{sec:supp_model}). Every skeleton value is computed from the tree by parametric rules, so the target needs no manual labels.

The projection is lossy, $A(P(T)) \neq T$. Assembling ground-truth skeletons recovers carrier topology, color, size, and side placement almost exactly, whereas material constants and emission parameters are inherited from the selected training element and relation edges are dropped. Relations are therefore neither predicted nor scored (\cref{tab:supp_provenance,tab:supp_gtskel}).

\subsection{Writing the skeleton with an LLM}
\label{sec:lora}

\paragraph{Serialization.}
The skeleton is serialized as a line-based domain-specific language (DSL). Each element is a block whose lines follow the dependency order of its fields, so that every decision is generated after the decisions it depends on (\cref{sec:supp_model}).

\paragraph{Constrained decoding.}
The model decodes greedily under a grammar: at every step it can only choose among the tokens that the grammar allows after the current prefix. The grammar is generated from the vocabulary and enforced with XGrammar~\cite{dong2025xgrammar} (see also~\cite{willard2023efficient,geng2023grammar}). It guarantees syntax and the closed vocabulary only; compilation and rendering are checked downstream.

\paragraph{Model and loss.}
We fine-tune an open LLM, Qwen3.5-9B~\cite{qwen2026qwen35}, with LoRA~\cite{hu2022lora}. In the \emph{both} setting the eight frames are appended in temporal order and randomly dropped during training. Most DSL tokens are formatting, while the difficulty lies in a few decisions such as the primitive and the technique, so we weight the cross-entropy by token type: the weight is small for formatting tokens, one for ordinary values, and larger for the difficult decisions. Weights, decoding limits, and further training details are provided in the supplementary material (\cref{sec:supp_model}).

\subsection{Screen layer and assembly}
\label{sec:assembly}
The LLM's skeleton is completed in three deterministic steps.

\paragraph{Assembly constraints.}
Assembly applies a short list of constraints from description keywords and physics; for example, a flicker technique is used only when the description mentions flicker, and a grounded vertical structure is placed on the ground.

\paragraph{Screen layer.}
Screen layers are rare in the training data, and the LLM almost never writes one. A small classifier trained on the same data predicts the screen layer instead, which raises its recall on the rendered hold-out from below 0.2 to above 0.8 at full precision (\cref{sec:supp_model}).

\paragraph{Assembly.}
For each predicted element, $A$ selects the training element of the same role and type that agrees on the most structural fields and overwrites its size, position, color, and camera with the predicted values. Assembly reads training rows only and never sees test ground truth.

\section{Experiments}
\label{sec:exp}

\subsection{Setup}
\label{sec:exp_setup}

\paragraph{Protocol and participants.}
Apart from a video generator scored as a reference, every participant delivers a three-second video rendered in UE on the same stage and lighting (\cref{sec:supp_impl}). Every track can use a shared library of 148 textures and 9 mesh props. The participants are Claude Opus 5.5, gpt-6.1-sol, gpt-6-astra, Kimi k3, GLM-5.3-flash, and the open Qwen3.8-27B. Writing an effect tree or UE code, the model is called directly: each round it writes a whole tree, or a UE Python script that builds the effect through the editor's API, and our pipeline renders it and returns the frames, for up to three rounds. As a native agent, the model runs inside a coding-agent product, Claude Code or Codex CLI, edits the same kind of script with its file tools, requests up to three preview renders when it chooses, and ends the task itself. Two baselines isolate the effect of training: delivering the training tree whose description is nearest to the prompt, and the untuned backbone with three in-context examples under the same grammar and assembly. ParticleGen and SpeLL have released no code or asset library, so they are compared by capability only (\cref{tab:compare}).

\paragraph{Structural metric.}
On held-out trees we measure how much of the structure is recovered. Let $K(T)$ be the multiset of element keys of a tree, where a key is the triple of element class, carrier topology, and spawn topology, and stage items such as the mannequin and props are removed. \emph{Element F1} is the F1 between the predicted and ground-truth keys, pooled over all trees of the test set. It is a structural diagnostic: it ignores timing, material constants, and relations, and visual correctness is measured on \bench. We also report the agreement of color and size bins on the assembled tree; camera errors are in \cref{tab:supp_holdout_full}.

\paragraph{Training.}
The final model is trained on the 14{,}064 trees of \cref{sec:engine}, with one LoRA per setting. Ablations use a \emph{reference configuration} that is trained on fewer D-syn trees and writes timing and hue only as bins rather than as numbers; it shows no significant difference in element F1 (\cref{sec:supp_model}).

\begin{figure*}[t]
  \centering
  \includegraphics[width=0.92\textwidth]{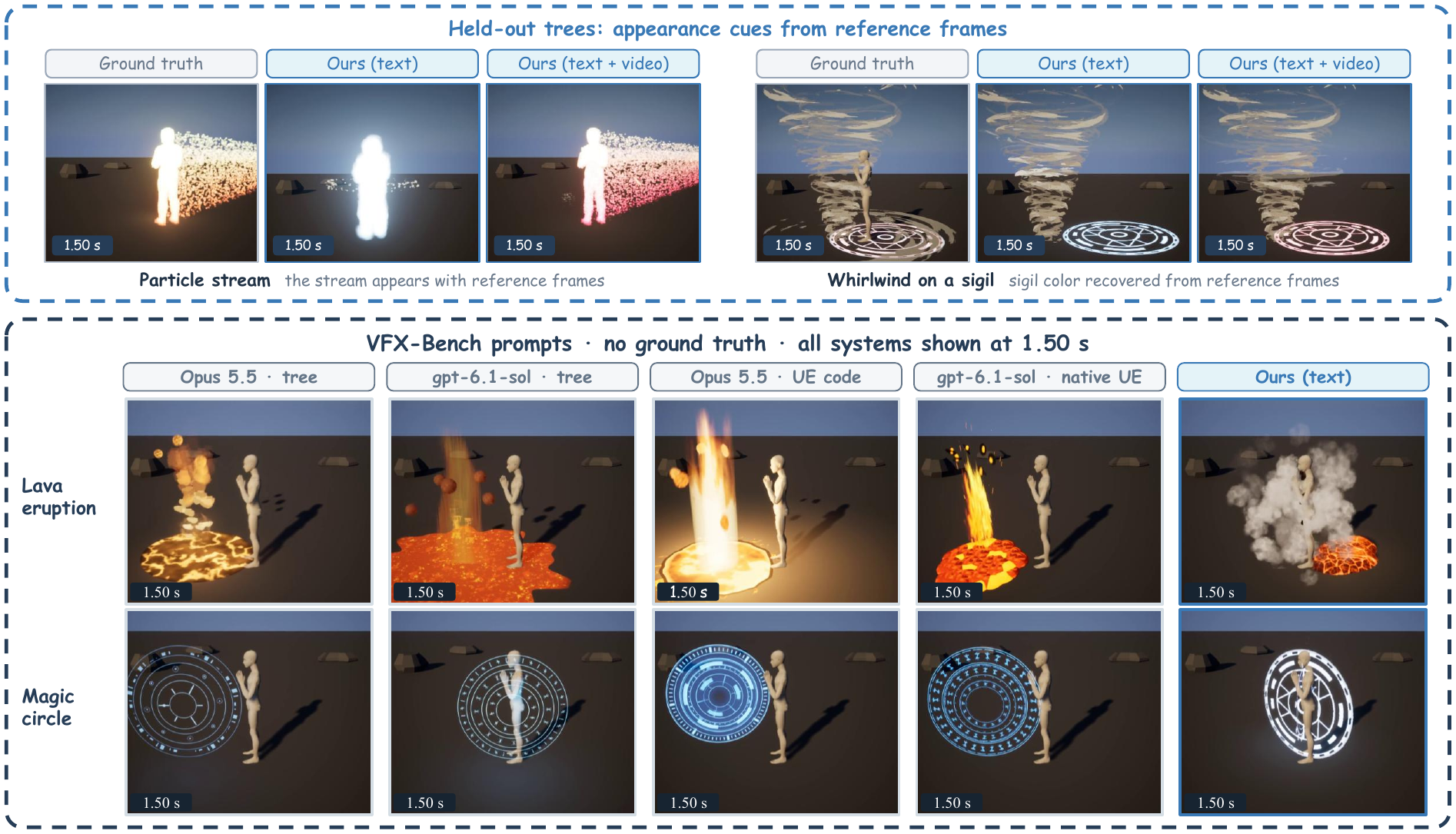}
  \caption{\textbf{Qualitative results.} Top: on held-out trees, \ours writes a glowing figure and a whirlwind over a sigil from text alone; with reference frames it adds the particle stream behind the figure and recovers the color of the sigil. Bottom: \bench prompts without ground truth, all systems at 1.50\,s: Opus 5.5 and gpt-6.1-sol writing trees, UE code / native UE, and \ours (text).}
  \label{fig:qual}
\end{figure*}

\subsection{Main results on VFX-Bench}
\label{sec:exp_bench}

\begin{table*}[t]
  \caption{\textbf{Main results on \bench} (small set, 144 prompts; 143 under \emph{both}). Total, the main metric, is the checklist accuracy of \cref{eq:acc}; Exec.\ is the delivery rate, Present the share of videos that show the requested effect, and the four middle columns the checklist accuracy by dimension. -- means not run. Top: three frontier models, each in up to three forms. Middle: \ours against other models. Bottom: training-free baselines. Effect-tree rows are named in bold. Within each model, the best Total among its forms is in bold, for \emph{text} and \emph{both} separately, as are the Totals of \ours; in the bottom block the best Total is in bold. UE code and native agent both deliver a UE Python script and differ in who runs the loop (\cref{sec:exp_setup}). The video generator delivers pixels, not an engine effect (\cref{sec:supp_bench}).}
  \label{tab:bench}
  \centering
  \footnotesize
  \setlength{\tabcolsep}{4pt}
  \renewcommand{\arraystretch}{0.92}
  \begin{tabular}{@{}lccccccc@{\hskip 10pt}ccc@{}}
    \toprule
    \multirow{2}{*}{System} & \multicolumn{7}{c}{text} & \multicolumn{3}{c}{both} \\
    \cmidrule(r{12pt}){2-8}\cmidrule(l{2pt}){9-11}
     & Exec. & Present & Motion & Material & Integr. & Readab. & \textbf{Total} & Exec. & Present & \textbf{Total} \\
    \midrule
    \textbf{Opus 5.5 · effect tree} & 1.00 & 0.89 & 0.69 & 0.80 & 0.79 & 0.81 & 0.75 & 1.00 & 0.89 & 0.75 \\
    Opus 5.5 · UE code & 0.98 & 0.85 & 0.71 & 0.69 & 0.76 & 0.75 & 0.74 & 0.96 & 0.87 & \textbf{0.77} \\
    Opus 5.5 · native agent & 1.00 & 0.88 & 0.73 & 0.81 & 0.79 & 0.83 & \textbf{0.77} & -- & -- & -- \\
    \midrule
    \textbf{gpt-6.1-sol · effect tree} & 1.00 & 0.87 & 0.62 & 0.70 & 0.74 & 0.80 & \textbf{0.69} & 1.00 & 0.88 & \textbf{0.71} \\
    gpt-6.1-sol · UE code & 0.68 & 0.37 & 0.28 & 0.35 & 0.31 & 0.39 & 0.29 & 0.46 & 0.20 & 0.15 \\
    gpt-6.1-sol · native agent & 0.90 & 0.66 & 0.55 & 0.41 & 0.56 & 0.55 & 0.57 & -- & -- & -- \\
    \midrule
    \textbf{gpt-6-astra · effect tree} & 1.00 & 0.85 & 0.62 & 0.67 & 0.72 & 0.75 & \textbf{0.68} & 1.00 & 0.91 & \textbf{0.76} \\
    gpt-6-astra · UE code & -- & -- & -- & -- & -- & -- & -- & 0.92 & 0.67 & 0.56 \\
    gpt-6-astra · native agent & 0.83 & 0.59 & 0.48 & 0.26 & 0.52 & 0.51 & 0.50 & -- & -- & -- \\
    \midrule
    Video generator (MiniMax-H3) · video only & 0.99 & 0.91 & 0.71 & 0.83 & 0.75 & 0.83 & 0.75 & -- & -- & -- \\
    \midrule
    \textbf{\ours (Qwen3.5-9B + LoRA)} & 1.00 & 0.36 & 0.11 & 0.20 & 0.23 & 0.31 & \textbf{0.17} & 1.00 & 0.40 & \textbf{0.18} \\
    \textbf{Kimi k3 · effect tree} & 0.99 & 0.25 & 0.10 & 0.13 & 0.18 & 0.24 & \textbf{0.13} & -- & -- & -- \\
    Kimi k3 · UE code & 0.19 & 0.04 & 0.01 & 0.00 & 0.02 & 0.02 & 0.02 & -- & -- & -- \\
    GLM-5.3-flash · native agent & 0.42 & 0.11 & 0.07 & 0.08 & 0.07 & 0.09 & 0.08 & -- & -- & -- \\
    Qwen3.8-27B (open) · UE code & 0.00 & 0.00 & 0.00 & 0.00 & 0.00 & 0.00 & 0.00 & 0.00 & 0.00 & 0.00 \\
    \midrule
    Retrieval: nearest training tree & 1.00 & 0.18 & 0.06 & 0.05 & 0.08 & 0.13 & \textbf{0.08} & 1.00 & 0.16 & \textbf{0.07} \\
    Qwen3.5-9B without fine-tuning & 1.00 & 0.10 & 0.02 & 0.02 & 0.03 & 0.06 & 0.03 & 0.99 & 0.07 & 0.02 \\
    \bottomrule
  \end{tabular}
\end{table*}

Fine-tuning lets a small open model beat both training-free baselines, but it does not yet approach frontier agents (\cref{tab:bench}). \ours renders a video for all prompts, and the executor reports an unsupported node in only one output. Its checklist accuracy of 0.17 is above the nearest training tree at 0.08 and the untuned backbone at 0.03 (\cref{sec:supp_impl}). It is also above the other models in the middle block of \cref{tab:bench}; the open Qwen3.8-27B delivers no video. It remains far below Opus 5.5 at 0.75. The video generator scores 0.75 on its pixels, level with the best agents, but its output cannot be loaded or edited in an engine. The failure is also of a different kind: \ours always delivers, but its video shows the requested effect in only 36\% of the prompts (the Present column), against 89\% for Opus 5.5. This matches the missing elements we observe on held-out data (\cref{sec:exp_qual}).

\subsection{Value of the representation}
\label{sec:exp_repr}

We next ask whether the effect tree helps a model that is not trained on it, by letting the same frontier model deliver in three forms under identical prompts, stage, and judges. The representation has three advantages (\cref{tab:bench}).

\begin{figure}[t]
  \centering
  \includegraphics[width=\linewidth]{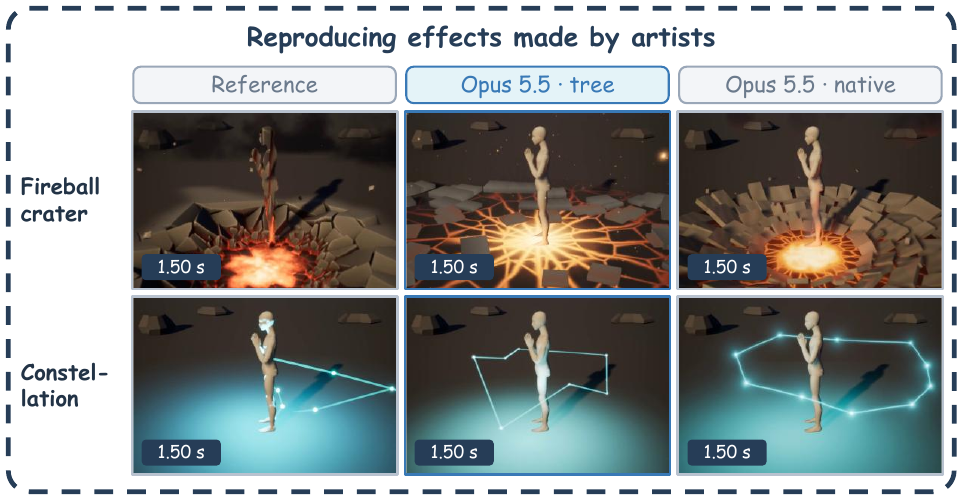}
  \caption{\textbf{Reproducing effects made by artists.} Two effects from a commercial effect pack: the original system, and Opus 5.5 reproducing it from the prompt and reference frames as an effect tree and as a native UE agent. Both forms reproduce the layout, the elements, and the timing; more examples, and the cases where native code is ahead, are in \cref{sec:supp_tutref}.}
  \label{fig:repro}
\end{figure}

\paragraph{Expressive enough to match native effects.}
On \bench, trees written by a frontier agent match what the same agent builds natively, or even exceed it. Although the tree confines the agent to our representation, Opus 5.5 scores 0.75 with trees, level with its UE code at 0.74 and within noise of its native agent at 0.77, the best native result. Both GPT agents score higher with trees than in their other forms (\cref{tab:bench}). Against effects made by artists, trees reproduce the layout, the elements, and the timing (\cref{fig:repro}), while native code stays ahead where the original relies on custom material code (\cref{sec:supp_tutref}).

\paragraph{Faster.}
Writing a tree takes about a quarter of the model time. For Opus 5.5 the median time per prompt is 3.5 minutes with trees, against about 12 with UE code and 13 as a native agent; for gpt-6.1-sol it is 2.4 minutes against 10.

\paragraph{More reliable.}
Writing trees, Opus 5.5, gpt-6.1-sol, and gpt-6-astra deliver every prompt, and Kimi k3 delivers 99\%. Writing UE code, gpt-6.1-sol delivers only 68\% of the prompts; the Exec column of \cref{tab:bench} gives the other forms. The executor also reports every field it ignores.

\paragraph{What the agents are given.}
No model has seen the effect tree before, whereas engine code is common in pretraining data; the agents work from a specification of the representation. For the agents, a carrier may also take a short shader snippet that rewrites only its own emissive and opacity. This is the only field of a tree that holds code; elements, timing, motion, and assets stay in the closed vocabulary, so the structure of the tree is unchanged. Unlike engine code, the tree is also a supervised target: \ours reaches 0.17 with a 9B model, without the specification or render feedback (\cref{sec:exp_bench}).

\paragraph{Across engines.}
The same tree runs in three engines (\cref{fig:xengine}). Scoring the trees predicted by \ours for the small set in each engine, under the camera predicted in the tree, gives a checklist accuracy (MiniMax judge) of 0.19 in UE, 0.16 in Unity, and 0.20 in Godot, with no significant difference. Supporting another engine therefore needs a new executor but no change to the model, its training data, or the prompts. Unity compiles 143 of the 144 trees and Godot all of them, each with a few reported degradations (\cref{sec:supp_crossengine}); a small check on Lottie 2D animation is in \cref{sec:supp_lottie}.

\subsection{What training adds}
\label{sec:exp_holdout}

\begin{table}[t]
  \caption{\textbf{Structural results and ablations} on 600 held-out trees; a / b are two runs. Color and size are bin agreement on the assembled tree under \emph{text}. The variants differ little in element F1, and removing the labels halves color agreement. Qwen2.5-VL-7B is a second backbone, trained without horizontal position. Camera errors are in \cref{tab:supp_holdout_full}.}
  \label{tab:holdout}
  \centering
  \small
  \setlength{\tabcolsep}{3pt}
  \resizebox{\linewidth}{!}{\begin{tabular}{@{}lcccc@{}}
    \toprule
    \multirow{2}{*}{Model} & \multicolumn{2}{c}{Element F1} & \multirow{2}{*}{Color} & \multirow{2}{*}{Size} \\
    \cmidrule(lr){2-3}
     & text & both & & \\
    \midrule
    Qwen2.5-VL-7B + LoRA & 0.609 & 0.682 & -- & -- \\
    Qwen3.5-9B + LoRA (reference) & 0.624 / 0.636 & 0.703 / 0.692 & 0.42 / 0.42 & 0.81 / 0.78 \\
    \quad without horizontal position & 0.633 / 0.630 & 0.700 / 0.704 & 0.44 / 0.46 & 0.80 / 0.79 \\
    \quad without position and labels & 0.645 / 0.627 & 0.709 / 0.697 & 0.20 / 0.21 & 0.65 / 0.65 \\
    \textbf{Final model} & 0.626 / 0.622 & 0.704 / 0.700 & 0.47 / 0.43 & 0.80 / 0.80 \\
    Structured head & 0.569 & 0.657 & -- & -- \\
    \bottomrule
  \end{tabular}}
\end{table}

\paragraph{Fine-tuning supplies the structure.}
The representation and the rules give no structure by themselves. On the 315 rendered held-out trees, the untuned backbone with the same grammar and assembly reaches an element F1 of 0.15. The fine-tuned model reaches 0.67, above 0.50 for the nearest training tree, and is also better on color and side placement, so it is not routing to a memorized tree.

\paragraph{Reference frames help.}
Adding frames raises element F1 by 0.08, mainly through precision. The model uses the content of the frames: on the rendered hold-out, mismatched frames lower element F1 by 0.16, whereas reversing their order changes little.

\paragraph{Placement and labels.}
Writing the horizontal position of each element in meters leaves structure unchanged and reduces the median horizontal distance to the matched element from 0.40 to 0.10\,m. Removing the discrete labels halves color-bin accuracy while element F1 stays the same.

\paragraph{Design choices.}
An LLM writing the DSL is better than a structured prediction head by up to 0.06 element F1, because the head's slots collapse onto one element type. One-sentence requests lower element F1 by 0.11 (\cref{sec:supp_model,sec:supp_treehead}).

\subsection{Qualitative results and failure analysis}
\label{sec:exp_qual}

On the rendered hold-out, the model recovers the structure of multi-part effects, and reference frames recover parts that the description alone misses (\cref{fig:qual}). The errors fall into four types: missing elements, the largest gap; omitted colors; collapsed forms, mostly shells and pillars; and misplacement, which the horizontal position fixes (\cref{fig:failures,tab:failure}).

\section{Conclusion}
\label{sec:conclusion}

We find that real-time effects can be generated as executable programs, and that a small program space makes their structure learnable. Because the output is a program rather than pixels, the same tree runs in UE, Unity, and Godot, and each of its fields can be edited directly. The effect tree lets a frontier agent match or even exceed its own native agent, faster and with every output executable, and its closed vocabulary gives a small open model a supervised target on which fine-tuning clearly helps. On \bench, however, the fine-tuned model is still far from frontier agents. We hope that the representation, the data engine, and \bench make real-time effects a tractable target for learned generative models. Videos of the comparisons are provided in the supplementary material.

\paragraph{Limitations and future work.}
\ours currently writes each tree in a single pass, while the agents can revise theirs after viewing the rendered frames; extending the model with such a render-and-edit loop is a promising next step. We also plan to predict relations between elements and material parameters, which the model currently inherits from training elements (more in \cref{sec:supp_limits}).

\section*{LLM Usage Statement}
We used large language models in the following parts of this work. \textbf{Data:} Claude wrote the appearance descriptions and short prompts of the training and held-out trees from rendered contact sheets and tree facts, rule-based validators check every description, and Claude Sonnet sub-agents labeled the identity, subject, and short-prompt tags of two D-syn batches (\cref{sec:engine}). \textbf{Benchmark:} Claude Opus drafted the \bench prompts and checklists, which were human-reviewed and frozen; MiniMax-H3 generated the reference videos; Qwen and MiniMax models judge the checklist items and Claude Opus 5.5 judges the subjective column; Claude Opus 5.5, gpt-6.1-sol, gpt-6-astra, Kimi k3, GLM-5.3-flash, and Qwen3.8-27B are evaluated as participants (\cref{sec:bench,sec:exp_setup}). \textbf{Model:} the model is a fine-tuned LLM, Qwen3.5-9B; bge-m3 and DINOv2 are used only as frozen encoders. The authors checked all generated content and take responsibility for it.

{
    \small
    \bibliographystyle{ieeenat_fullname}
    \bibliography{main}
}

\clearpage
\maketitlesupplementary
\setcounter{section}{0}\setcounter{table}{0}\setcounter{figure}{0}
\renewcommand{\thesection}{S\arabic{section}}\renewcommand{\thetable}{S\arabic{table}}\renewcommand{\thefigure}{S\arabic{figure}}
\renewcommand{\theHsection}{S\arabic{section}}\renewcommand{\theHtable}{S\arabic{table}}\renewcommand{\theHfigure}{S\arabic{figure}}

This supplementary material follows the order of the main paper. \Cref{sec:supp_schema} lists the full schema, \cref{sec:supp_engine} details the data engine, \cref{sec:supp_bench} details \bench and its judges, and \cref{sec:supp_model,sec:supp_treehead} detail the model and its ablations. \Cref{sec:supp_impl,sec:supp_crossengine,sec:supp_tutref,sec:supp_lottie} give the experimental setup and further experiments, \cref{sec:supp_related} extends the comparison with related work, and \cref{sec:supp_limits} lists further limitations and the use of third-party assets. Section, table, figure, and equation numbers without the prefix S refer to the main paper.

\section{Full schema}
\label{sec:supp_schema}
This section gives the values of all 48 enumerations, the units of numeric fields, and the rules of the closed asset vocabulary. \Cref{tab:supp_schema} lists every enumeration of the schema with its values. The asset banks are 799 textures in 15 classes, 237 meshes in 12 classes, 69 flipbook atlases in 7 classes, and 137 baked fluid vertex-animation clips in 7 styles; the 148 textures with public licenses, together with 9 mesh props, form the shared library that every \bench track can use, while the assembly templates of \ours come from its training trees; an asset reference such as \texttt{bank:glow\_point\{edge:soft\}} names a class, optional attributes, and an optional index, and the executor resolves it to a concrete file.

\begin{table*}[t]
  \caption{\textbf{Closed vocabulary.} All 48 enumeration sites (328 values in total; 40 distinct value sets, listed once each). Numeric fields carry physical units (cm / m, s, deg, cm/s, m/s) tied to the stage scale with one character height equal to 1.75\,m; asset references are written as class + attributes + index and resolved by the executor against the closed asset banks.}
  \label{tab:supp_schema}
  \centering
  \scriptsize
  \setlength{\tabcolsep}{3pt}
  \begin{tabular}{@{}p{5.8cm}rp{10.0cm}@{}}
    \toprule
    Enumeration (schema path) & $|V|$ & Values \\
    \midrule
    \texttt{carrier/appearance/techniques/technique} & 49 & uv\_scroll, flipbook, dissolve, fresnel, distortion, iridescent, wetness, polar\_sweep, vertex\_displacement, color\_ramp, depth\_fade, temperature\_ramp, fake\_volume\_lighting, channel\_packed\_decode, noise\_mask, lens\_flare, flicker, posterize, desaturate, flash, vignette, glow\_boost, chromatic, dim, tint, contrast, radial\_blur, shockwave, invert, pixelate, fisheye, water\_ripple, heat\_haze, edge\_blur, ghost, color\_keep, noise, scanlines, glitch, focus\_shift, halftone, outline, ink\_wash, comic, thermal, speed\_lines, lens\_drops, lens\_frost, sketch \\
    \texttt{motionBlock/technique} & 26 & turbulence, force, velocity\_direction, orbit, gather\_scatter, projectile\_arc, transform\_curve, vat\_baked, conform\_to\_target, flow\_along\_spline, tumble, reveal\_progress, collision, inherit\_source\_motion, camera\_relative, offset\_position, region\_mask, drag, connect\_target, tile\_warp, integration, vector\_field\_force, camera\_shake, camera\_punch, hit\_stop, slow\_mo \\
    \texttt{spawn/topology/technique} & 19 & single\_placement, sphere, hemisphere, arc\_circle, ring\_stack, box, cylinder, torus, mesh\_surface, skinned\_surface, point\_cache\_form, spline\_trajectory, stroke\_set, bundle, sequential, cone, line, signed\_distance\_field, depth\_buffer \\
    \texttt{parameters/type} & 18 & float, int, bool, enum, vec2, vec3, vec4, position, quat, matrix, float\_curve, color\_curve, vector\_curve, color, texture, material, mesh, data\_interface \\
    \texttt{carrier/appearance/lighting} & 13 & unlit, lit, smoke\_lit, six\_way, specular\_color, translucent, simple\_lit, simple\_lit\_translucent, shader\_graph, distortion, decal\_surface, volumetric, subsurface \\
    \texttt{carrier/topology} & 12 & billboard, mesh, strip, light, decal, volume, point, component, cube, sphere, line, screen \\
    \texttt{parameters/unit} & 11 & cm, m, cm\_per\_s, m\_per\_s, deg, deg\_per\_s, s, hz, normalized, count, unitless \\
    \texttt{asset/kind} & 8 & texture, flipbook, six\_way\_lightmap, motion\_vector, mesh, point\_cache, vat\_bundle, gradient \\
    \texttt{carrier/bindings/facing} & 8 & camera\_plane, camera\_position, velocity\_aligned, custom\_axis, mesh\_orientation, advanced, look\_at\_position, look\_at\_line \\
    \texttt{element/anchor} & 8 & none, root, chest, head, hand\_l, hand\_r, feet, orbit\_body \\
    \texttt{element/role} & 8 & main\_form, support\_form, trail, detail, ambient, event\_burst, light\_source, environment \\
    \texttt{driver} & 7 & constant, curve\_over\_life, speed, age, distance\_travelled, random, external\_signal \\
    \texttt{phase/envelope/curve} & 7 & constant, linear\_up, linear\_down, ease\_in, ease\_out, pulse, flicker \\
    \texttt{collisionBlock/shape} & 6 & sphere, oriented\_box, cone, plane, signed\_distance\_field, depth\_buffer \\
    \texttt{relations/type} & 6 & emits, triggers, spawns, conforms, samples, illuminates \\
    \texttt{spawn/rates/technique} & 6 & burst, constant, event\_driven, per\_unit, variable\_rate, periodic\_burst \\
    \texttt{carrier/appearance/blend} & 5 & additive, alpha, masked, alpha\_composite, opaque \\
    \texttt{element/kind} & 5 & particle, particle\_strip, mesh, spawn\_machine, screen \\
    \texttt{carrier/appearance/emissive/mode} & 4 & none, single\_channel, map, multiply \\
    \texttt{carrier/render\_state/cull} & 4 & default, front, back, off \\
    \texttt{carrier/render\_state/z\_test} & 4 & default, less, less\_equal, always \\
    \texttt{parameters/level} & 4 & S0, S1, S2, S3 \\
    \texttt{phase/trigger} & 4 & loop, burst, event, timeline\_clip \\
    \texttt{carrier/appearance/uv\_animation/mode} & 3 & default, flipbook, scale\_and\_bias \\
    \texttt{carrier/primitive} & 3 & triangle, quad, octagon \\
    \texttt{carrier/render\_state/sort} & 3 & auto, off, on \\
    \texttt{carrier/render\_state/z\_write} & 3 & default, on, off \\
    \texttt{collisionBlock/behavior} & 3 & none, collide, kill \\
    \texttt{parameters/observability} & 3 & observed, prior\_filled, uncertain \\
    \texttt{parameters/writable} & 3 & direct, needs\_user\_param\_promotion, not\_writable \\
    \texttt{carrier/appearance/shading\_source} & 2 & context, external\_asset \\
    \texttt{carrier/size\_mode} & 2 & world, screen\_space \\
    \texttt{collisionBlock/mode} & 2 & solid, inverted \\
    \texttt{constraints/class} & 2 & capability, semantic \\
    \texttt{constraints/kind} & 2 & requires, excludes \\
    \texttt{element/backend/mode} & 2 & standard, stateless \\
    \texttt{element/backend/sim\_target} & 2 & cpu, gpu \\
    \texttt{element/if:kind} & 2 & particle, particle\_strip \\
    \texttt{element/space} & 2 & local, world \\
    \texttt{parameters/domain/scale} & 2 & linear, log \\
    \bottomrule
  \end{tabular}
\end{table*}

\section{Data engine details}
\label{sec:supp_engine}
\paragraph{Seeds and measured parameters.}
The 384 seed trees are reproduced by hand from the tutorial archive. Emitter and material parameters are measured in the engine from the effects as built. D1 adds about 700 parameter-perturbed variants of the seeds (duration, brightness, texture, size, color, and part removal).

\paragraph{Recombination sampler.}
Each D-syn tree starts from a base of one of several kinds: \emph{orig} (a training seed as is), \emph{cross} (the main core of tree A, \ie, the main element and the elements directly related to it, plus one to four non-main elements drawn from other families by role template), \emph{pair} and \emph{triple} (two or three cores combined), \emph{micro} (one non-main element added to or removed from a seed), and \emph{coarse} (carrier-stage $\times$ spawn-topology combinations absent from D0, filled with a same-stage template). Further kinds add, by quota, second subjects, contrast variants, explosions, on-body effects, airborne liquid blobs, and others (ambient, shells, dark effects, overhead placement, rings, domes, chains). Leaves are then re-sampled: discrete leaves only from an allow-list gated by carrier stage; textures from the whole bank, class-uniform then entry-uniform, with a soft shape constraint (elongated classes on strips, pillars, and arcs; round classes on discs, spheres, and cards; 20\% of violations let through); numeric leaves from the per-(role, kind, leaf) empirical distribution of D0, 70\% uniform within the 5--95th percentile range widened by 20\% and 30\% log-uniform within [min/3, max$\times$3]; colors by a uniform hue rotation applied to the color and its ramp end, keeping the donor's saturation and value; and the whole-tree duration scaled by $U(0.7, 1.5)$. Filters: schema validity; 2--8 elements, at most one environment and two light-source elements; de-duplication by skeleton hash plus texture-class tuple; per-form caps; test families are never donors, and trees with more than 8 elements are never donors.

\paragraph{Quality gate.}
Every tree is rendered (3\,s, 90 frames) and passes a pixel check and a description-time review. Of 20{,}817 rendered rows, 17{,}430 (84\%) are kept; most rejections are renders whose main form does not match the sampled form word, followed by textures that read as square cards, broken renders, overexposure, and empty frames. The training trees and the two hold-outs are drawn from rows that pass the gate; not every passing row is used.

\paragraph{Data accounting and splits.}
The final model is trained on 14{,}064 trees: 1{,}090 seed and perturbed trees (D0 / D1) and 12{,}974 recombined trees (D-syn). The \emph{reference configuration} used in the ablations is trained on 12{,}267 of these trees: the same 1{,}090 D0 / D1 trees and 11{,}177 D-syn trees, without the 1{,}797 trees of two targeted batches. Reserving the core families and the trees built on them gives two structural hold-outs, unseen families (1{,}365 trees) and unseen combinations of parts (999 trees); 300 trees are drawn from each for structural evaluation, and the model outputs on 315 of them (141 from unseen families, 174 from unseen combinations) are also rendered and compared with the ground-truth renders.

\paragraph{Columns of the statistics table.}
In \cref{tab:stats}: Elem./tree counts all elements, including light sources and environment. The category mix (particles / meshes / fluids / compositions) is computed for trees from carrier kinds (a tree with a fluid vertex-animation asset is a fluid; otherwise particle-only, mesh-only, or both) and for \bench from the prompt labels, where a further 8\% are post-processing prompts; in trees, post-processing appears as an added screen layer (2.9\% of training trees, 70 of the 315 rendered hold-out trees, none in D0); percentages are rounded independently. Attach.\ is the share of trees with a point-cloud asset or a conform relation, and the attachment slice for \bench. Desc.\ len.\ is the median length in Chinese characters of the long description (long / short prompt for \bench).

\paragraph{Descriptions and labels.}
Descriptions are written by Claude from an 8-frame contact sheet, a motion sheet where available, and tree facts (fixed size, height, and position words, timing). A rule validator rejects implementation and provenance words (English and Chinese lists, \eg, emitter, material, texture, flipbook, point cloud, tutorial), taxonomy jargon, internal codes, lengths outside 40--260 characters, and descriptions without the fixed size words (fingertip, palm, arm, one person, larger than a person). An automatic audit compares the color words with the hue distribution of effect pixels on the contact sheet and requires at least three evidence frames; a second model reviews each description, and conflicts are adjudicated by a human. Discrete labels (pose, size, position, 18 identity words, screen layer) are derived from the tree by parametric rules; for two D-syn batches, Claude Sonnet sub-agents labeled the identity, subject, and short-prompt tags instead.

\paragraph{Dedicated pipelines.}
Simulated fluids: an offline viscous-flow simulation (per-style stiffness, relaxation time, volume, and slope) is baked to vertex animation; the bank holds 137 clips in 7 styles (gold, lava, mercury, poison, slime, blood, mud) plus airborne blob clips, and a tree references a clip by style and index. Attachment: a humanoid point cloud with a conform relation keeps on-body effects on the surface. Pyrotechnics: fire, smoke, and explosion cards are dispatched to selectable Niagara template variants. Screen effects: a \texttt{screen} element kind carries post-processing techniques (\eg, posterize, tint, vignette) with its own trigger.

\section{VFX-Bench details}
\label{sec:supp_bench}
\paragraph{Category rules.}
Simulated fluids and post-processing are special carriers classified by the main subject: an effect whose main body is a liquid continuum is a fluid even if it has splashes or sparks, and an effect whose main body is a full-screen layer is post-processing even if a fireball appears. Lighting, reflections, and shadows count as illumination, not as parts. Beyond the main categories, 13 appearance groups serve only as coverage tags; attachment describes where an effect is bound, and both particles and meshes can be attached, so it is a slice rather than a main category. The taxonomy is used to report results and to check coverage; it does not restrict what the prompts may ask for.

\begin{figure*}[t]
  \centering
  \includegraphics[width=\textwidth]{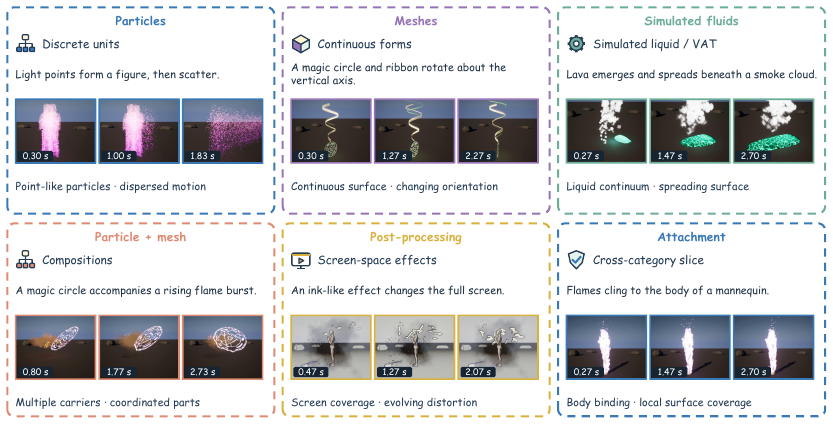}
  \caption{\textbf{Five main categories and the attachment slice.} Particles (discrete units), meshes (continuous forms), simulated fluids (liquid / VAT), particle + mesh (compositions) and post-processing (screen-space effects), plus the cross-category attachment slice. Each panel shows a prompt excerpt, renders at three timestamps and the cue that defines the category.}
  \label{fig:taxonomy}
\end{figure*}

Checklist item types: timing 1294, position and scale 1078, color 763, form 518, exclusivity 488, subject 486, parts 483, readability 435, dissipation 413, reaction 43. Example (long prompt, translated): ``White snowflakes keep drifting in from the top of the frame and slowly fall \ldots\ looping seamlessly.'' \Cref{tab:supp_groups} gives the distribution of prompts over the 13 appearance groups and the five main categories. Under the category rule used for \bench, any two carrier types form a composition, and a prompt whose main body is a liquid continuum is a simulated fluid, which moves 22 prompts from compositions to simulated fluids.

\begin{figure*}[t]
  \centering
  \includegraphics[width=\textwidth]{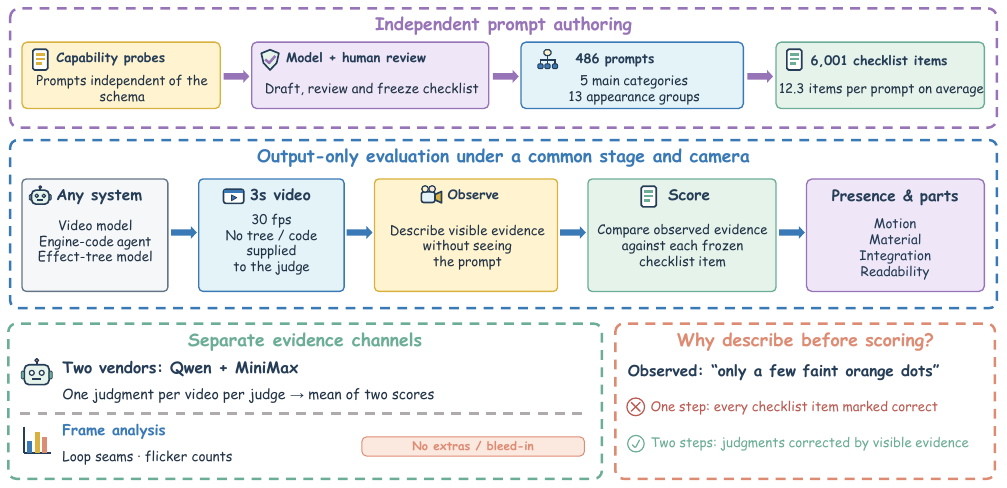}
  \caption{\textbf{Building and judging \bench.} Top: prompts are written independently of the schema; a model drafts checklists that are human-reviewed and frozen, giving 486 prompts (5 main categories, 13 appearance groups) and 6{,}001 checklist items (12.3 per prompt). Middle: any system (video model, engine-code agent, effect-tree model) delivers only a 3\,s video under a common stage and camera, and the judge never sees a tree or code. The judge first describes the visible evidence without the prompt, then checks each frozen item, yielding presence \& parts, motion, material, integration and readability scores. Bottom left: two vendors (Qwen, MiniMax) judge each video once and the scores are averaged; loop seams and flicker counts come from separate frame analysis. Bottom right: a one-step judge marks every item correct, while describing first corrects it from ``only a few faint orange dots''.}
  \label{fig:judge}
\end{figure*}

\paragraph{Judging protocol.}
Under \emph{text}, every system receives the long prompt. Each video is judged in two calls to the same model. \emph{Step 1 (blind description).} The judge sees only the video and a stage note, not the prompt, and is asked to describe what is actually visible: the background, whether a character is present, every effect element beyond background and character (shape, color, position, screen coverage, change over time), and whether the effect is obvious or faint; ``almost no effect'' is an allowed answer. The stage note lists exactly what the stage contains for this prompt (sky, ground, distant rocks, the static side-on mannequin when the prompt needs a character, grey pillars for post-processing prompts, and any stage props the prompt names), so that anything else counts as an object outside the description; it also gives the scale ruler (the mannequin is 1.75\,m tall and about 0.5\,m wide; about 3.8\,m of width and 2.6\,m of height are visible at the stage center) and states that the mannequin never moves, so items that mention a character's action are judged on the effect alone. \emph{Step 2 (checklist).} The judge receives the prompt, its own step-1 description, and the frozen checklist as a list of statements about the frames, and marks each statement true or false, one fact per item, ignoring any text rendered in the frames. It also gives eight anchored 1--4 grades (trajectory, rhythm, decay, density, spatial alignment, color unity, scale and framing, material; the lowest applicable anchor wins) and two overall judgments, \texttt{category\_ok} (the effect is the described kind of thing, \eg, fire rather than ice) and \texttt{overall\_match}; output is strict JSON. Under \emph{both}, the reference frames are shown first and an extra \texttt{ref\_match} grade is collected, but checklist items are judged on the submitted video only. For example, one-step judging marks every item correct for a video showing ``only a few faint orange dots'', and two-step judging corrects it (\cref{fig:judge}).

\paragraph{Subjective column.}
The subjective column follows an artist-review rubric: style consistency for every prompt, rhythm for particle prompts, and particle--texture fit, hierarchy, and visual noise for compositions. It is judged by Claude Opus 5.5 from 8 frames, gated by the checklist judges (a video in which both find no effect takes the lowest grade), and reported separately (\cref{sec:supp_impl}); it never enters the checklist score, and \cref{tab:bench} has no such column.

\paragraph{Inter-judge agreement.}
On the 3{,}517 small-set videos of the systems in \cref{tab:bench} and \cref{tab:supp_bench} that both judges scored, they agree on 80\% of the 42{,}645 checklist items and on whether the effect appeared at all for 84\% of the videos; per-video checklist scores correlate at Pearson 0.70 (Spearman 0.64). Over all these videos the two judges' means are equal, but for individual systems they differ by up to about 0.2: Qwen scores the native agents, the agent-written effect trees, and the video generator higher, and MiniMax the Python tracks. The 26 systems with at least 20 such videos therefore rank similarly but not identically (Spearman 0.84; 0.96 over the 15 \emph{text} rows of \cref{tab:bench} that deliver a video), which is why the main results average the two judges. Per-video disagreement is substantial, and system differences below about 0.05 should not be read as rankings; the 1--4 grades differ by 0.5--0.7 of a level on average.

\paragraph{Human calibration.}
To check the judges against human ratings, 20 raters scored a stratified sample of \bench prompts: 40 single-effect prompts drawn by appearance group from the 94 single-effect prompts that, at the time of the study, had been delivered by four systems (\ours, Opus 5.5 trees, the Opus 5.5 native agent and gpt-6-astra trees, all under \emph{text}), the four clips of a prompt shown in random order and labelled A--D at the judges' resolution (512\,px, 12\,fps), the same frozen checklist marked true or false item by item, and an optional 1--5 overall grade; gating and scoring follow the judges' rule. We report all 40 prompts (160 videos). The raters agree with the two judges on 72\% of the non-subject checklist items on average, close to the 76\% at which the two judges agree with each other on these videos, and on whether the effect appeared for 125 of 160 videos with MiniMax and 138 of 157 with Qwen. Per-video scores correlate with the average of the two judges at Pearson 0.65 (Spearman 0.60), against 0.61 between the two judges. The judges are stricter: the raters' mean score is 0.77 against 0.49 for MiniMax and 0.62 for Qwen, and 27 of the 46 videos that differ from MiniMax by 0.5 or more are cases where the judge's appearance gate rejected an effect the raters saw, nine of them renders of \ours, the most for any system (raters 0.32 vs.\ 0.10 for the judge average). Under the raters and either judge, \ours is last (\ours 0.32, Opus trees 0.95, Opus native agent 0.87, astra trees 0.92 by the raters; 0.10 / 0.72 / 0.74 / 0.67 by the judge average). The three agent systems lie close together and their order depends on who scores: the raters put both tree systems above the Opus native agent, and the judges put the native agent first. There are 20 raters and the sample is small, so this calibrates the direction of the conclusions, not the absolute scores.

\paragraph{Gating and aggregation.}
A prompt counts as \emph{effective} only if the subject item is true and \texttt{category\_ok} holds; otherwise every score of that prompt takes the lowest value. The Present column of \cref{tab:bench} is the share of prompts that pass this gate, with undelivered prompts counted as failing, aggregated over the two judges like the checklist score. The checklist score is the fraction of true items among applicable items, excluding the subject item and the exclusivity item (``no extras or bleed-in''), which is reported separately; items that require actor or target motion are marked not applicable on the static stage and leave the denominator. In \cref{eq:acc}, $I_q$ is this set of applicable items; $\delta_q$ only marks delivery, and the subject item and \texttt{category\_ok} act as a separate gate that sets the prompt's score to zero when they fail. Dimension scores aggregate items by their dimension tag (presence and parts, motion, material, integration, readability). Each vendor judges each video once at temperature 0, and the two vendors' scores are averaged; the subjective column is collected in a third call to Claude Opus 5.5 and never enters the checklist score.

\paragraph{Frame-analysis items.}
Items a VLM cannot judge reliably are computed from frames at 128-pixel grey resolution. An effect-energy curve $e(t)$ is the mean absolute difference between frame $t$ and an empty-stage plate (the plate matching the prompt's stage; the temporal median frame when no plate matches, \eg, for other engines). \emph{Loop seam}: the difference between the last and the first frame, accepted when it is below an absolute threshold or below a fixed ratio of the median adjacent-frame difference. \emph{Flash count}: the number of peaks of mean brightness above the baseline. \emph{Timeline}: the onset time of the first event and the interval of periodic pulses from $e(t)$. Items about several parts appearing in the same frame are marked not applicable.
\begin{table}[h]
  \caption{\textbf{\bench prompts by appearance group.} Columns P / M / F / C / S are the five main categories (particles, meshes, simulated fluids, compositions, post-processing) under the fluid-first rule of \cref{sec:supp_bench}; L1--L3 are difficulty levels. The attachment slice is the ``status \& attachment'' group (27 prompts).}
  \label{tab:supp_groups}
  \centering
  \small
  \setlength{\tabcolsep}{3pt}
  \resizebox{\linewidth}{!}{\begin{tabular}{@{}lccccccc@{}}
    \toprule
    Appearance group & $n$ & P & M & F & C & S & L1 / L2 / L3 \\
    \midrule
    Spheres \& shells & 51 & 11 & 26 & 0 & 14 & 0 & 9 / 32 / 10 \\
    Cards \& props & 46 & 1 & 25 & 0 & 20 & 0 & 9 / 24 / 13 \\
    Beams \& lines & 44 & 3 & 24 & 1 & 16 & 0 & 8 / 22 / 14 \\
    Sigils \& rings & 40 & 4 & 26 & 1 & 9 & 0 & 8 / 21 / 11 \\
    Puffs \& bursts & 39 & 23 & 4 & 0 & 12 & 0 & 7 / 24 / 8 \\
    Fluids \& melts & 39 & 5 & 0 & 31 & 3 & 0 & 9 / 21 / 9 \\
    Motion \& projectiles & 38 & 12 & 13 & 1 & 12 & 0 & 8 / 19 / 11 \\
    Post-processing \& screen & 38 & 0 & 0 & 0 & 0 & 38 & 10 / 18 / 10 \\
    Forms \& growth & 36 & 7 & 13 & 0 & 16 & 0 & 8 / 19 / 9 \\
    Ambient \& weather & 34 & 22 & 3 & 0 & 9 & 0 & 11 / 14 / 9 \\
    Wraps \& ribbons & 28 & 0 & 22 & 1 & 5 & 0 & 6 / 15 / 7 \\
    Status \& attachment & 27 & 6 & 12 & 0 & 9 & 0 & 5 / 15 / 7 \\
    Hits \& destruction & 26 & 7 & 3 & 0 & 16 & 0 & 6 / 13 / 7 \\
    \midrule
    Total & 486 & 101 & 171 & 35 & 141 & 38 & 104 / 257 / 125 \\
    \bottomrule
  \end{tabular}}
\end{table}

\paragraph{Distance from the training data.}
To check that \bench is not drawn from our training distribution, we compare each text with its nearest description in the full training pool (all D0 and D-syn descriptions that passed the quality gate; character 2--4-gram TF-IDF, cosine similarity) and test whether it shares any 12-character span with a training description. \bench long prompts have a median nearest-neighbor similarity of 0.07 (90th percentile 0.10, maximum 0.16), below both structural hold-outs (unseen families 0.11, unseen combinations 0.10) and below training descriptions among themselves (0.12, same-source augmentations excluded). Only 2 of 486 prompts (0.4\%) share a 12-character span with a training description, versus 74\% and 76\% for the two hold-outs and 84\% within the training pool. Prompts and descriptions are written by different processes, so part of this gap is stylistic; a sentence-embedding check (bge-small-zh, cosine similarity to the nearest training description) gives the same ordering, with a median of 0.81 for \bench prompts (90th percentile 0.86, maximum 0.91) against 0.89 / 0.90 for the hold-out sets and 0.90 for training descriptions among themselves. Recomputed against only the 13{,}760 distinct descriptions of the 14{,}064 rows that train the final model, the numbers are unchanged (TF-IDF median 0.08, 90th percentile 0.10, maximum 0.16; sentence-embedding median 0.81; the same 2 of 486 prompts share a span).

\paragraph{Full results.}
\Cref{tab:supp_bench} breaks results down by dimension. The last rows of the \emph{text} block involve no engine: in the Python tracks the model writes Python code that draws the frames itself, and the video generator outputs pixels. What they deliver is only a video, which cannot be loaded or edited in an engine. The video generator stays in the main table because it produces the reference videos of the \emph{both} setting, so its row shows what the reference itself scores; the Python tracks are reported only here.

\paragraph{Reference videos scored as a submission.}
To see how closely the reference videos follow the prompts, we submit the 143 reference videos to \bench as if they were the output of a system. The videos are generated by MiniMax-H3 from the prompt and a first frame of the stage. Judged under the rule of the main table, they score 0.75 (Qwen 0.80, MiniMax 0.71), and the requested effect appears in 91\% of the videos; this is the video generator row of \cref{tab:bench}. Opus in the \emph{both} setting scores 0.75 with trees and 0.77 with UE code. The reference videos follow the prompts about as well as the best systems do, but they are not a perfect target. The checklist is written from the prompt text, so a system that sees both inputs can satisfy items that the reference video misses.

\paragraph{Prompts outside the small set.}
The 144-prompt small set is chosen by coverage rules, not by any system's scores: 120 prompts are stratified by appearance group, in proportion to the full set, and within each group by difficulty, character, and main category; 24 more are added greedily until every evaluation aspect and appearance type reaches a minimum count, with at least 12 multi-effect prompts and 20 material items. On the other 342 prompts, two systems of \cref{tab:bench} were also run in the same form and judged by MiniMax, with undelivered prompts counted as 0. \ours scores 0.18 $[0.16, 0.21]$ (0.18 $[0.15, 0.21]$ over the 314 single-effect prompts) against 0.19 on the small set, and the Opus 5.5 native agent scores 0.71 $[0.67, 0.75]$ against 0.67. Both stay at their small-set level, and the gap between them is similar on the rest of \bench.

\begin{table*}[t]
  \caption{\textbf{Full \bench results.} Rows follow the rule of \cref{tab:bench}: all 144 small-set prompts for \emph{text} and 143 for \emph{both}, undelivered prompts counted as zero, Qwen and MiniMax averaged. The five dimensions aggregate checklist items by their dimension tag, ``no extra'' is the exclusivity item, and checklist accuracy has a cluster-bootstrap 95\% interval (prompts are resampled as clusters). Presence \& parts is a dimension score, not the Present share of \cref{tab:bench}.}
  \label{tab:supp_bench}
  \centering
  \small
  \setlength{\tabcolsep}{4pt}
  \resizebox{\linewidth}{!}{\begin{tabular}{@{}llcccccccc@{}}
    \toprule
    System & Cond. & Pres.\ \& parts & Motion & Material & Integr. & Readab. & No extra & Checklist & Exec. \\
    \midrule
    Opus 5.5 · effect tree & text & 0.77 & 0.69 & 0.80 & 0.79 & 0.81 & 0.88 & 0.75 {\scriptsize[0.71, 0.79]} & 1.00 \\
    Opus 5.5 · UE code & text & 0.75 & 0.71 & 0.69 & 0.76 & 0.75 & 0.83 & 0.74 {\scriptsize[0.69, 0.78]} & 0.98 \\
    Opus 5.5 · native agent & text & 0.78 & 0.73 & 0.81 & 0.79 & 0.83 & 0.85 & 0.77 {\scriptsize[0.73, 0.81]} & 1.00 \\
    gpt-6.1-sol · effect tree & text & 0.71 & 0.62 & 0.70 & 0.74 & 0.80 & 0.85 & 0.69 {\scriptsize[0.65, 0.73]} & 1.00 \\
    gpt-6.1-sol · UE code & text & 0.30 & 0.28 & 0.35 & 0.31 & 0.39 & 0.36 & 0.29 {\scriptsize[0.23, 0.36]} & 0.68 \\
    gpt-6.1-sol · native agent & text & 0.58 & 0.55 & 0.41 & 0.56 & 0.55 & 0.65 & 0.57 {\scriptsize[0.51, 0.64]} & 0.90 \\
    gpt-6-astra · effect tree & text & 0.70 & 0.62 & 0.67 & 0.72 & 0.75 & 0.83 & 0.68 {\scriptsize[0.64, 0.72]} & 1.00 \\
    gpt-6-astra · native agent & text & 0.50 & 0.48 & 0.26 & 0.52 & 0.51 & 0.58 & 0.50 {\scriptsize[0.43, 0.57]} & 0.83 \\
    Kimi k3 · effect tree & text & 0.14 & 0.10 & 0.13 & 0.18 & 0.24 & 0.24 & 0.13 {\scriptsize[0.10, 0.17]} & 0.99 \\
    Kimi k3 · UE code & text & 0.02 & 0.01 & 0.00 & 0.02 & 0.02 & 0.03 & 0.02 {\scriptsize[0.01, 0.03]} & 0.19 \\
    GLM-5.3-flash · native agent & text & 0.08 & 0.07 & 0.08 & 0.07 & 0.09 & 0.11 & 0.08 {\scriptsize[0.04, 0.12]} & 0.42 \\
    Qwen3.8-27B (open) · UE code & text & 0.00 & 0.00 & 0.00 & 0.00 & 0.00 & 0.00 & 0.00 {\scriptsize[0.00, 0.00]} & 0.00 \\
    \midrule
    MiniMax-H3 video generator · video only & text & 0.75 & 0.71 & 0.83 & 0.75 & 0.83 & 0.90 & 0.75 {\scriptsize[0.72, 0.79]} & 0.99 \\
    Opus 5.5 · Python draws the video, no engine & text & 0.76 & 0.70 & 0.78 & 0.76 & 0.81 & 0.88 & 0.75 {\scriptsize[0.71, 0.78]} & 1.00 \\
    gpt-6.1-sol · Python draws the video, no engine & text & 0.58 & 0.53 & 0.44 & 0.60 & 0.64 & 0.70 & 0.57 {\scriptsize[0.51, 0.62]} & 0.96 \\
    gpt-6.1-sol · Python draws the video, native agent (Codex CLI), no engine & text & 0.74 & 0.68 & 0.72 & 0.72 & 0.79 & 0.88 & 0.72 {\scriptsize[0.68, 0.77]} & 1.00 \\
    gpt-6-astra · Python draws the video, no engine & text & 0.72 & 0.65 & 0.66 & 0.75 & 0.84 & 0.85 & 0.70 {\scriptsize[0.66, 0.74]} & 0.99 \\
    \midrule
    Opus 5.5 · effect tree & both & 0.74 & 0.72 & 0.82 & 0.74 & 0.86 & 0.86 & 0.75 {\scriptsize[0.70, 0.79]} & 1.00 \\
    Opus 5.5 · UE code & both & 0.75 & 0.78 & 0.79 & 0.81 & 0.84 & 0.84 & 0.77 {\scriptsize[0.72, 0.82]} & 0.96 \\
    gpt-6.1-sol · effect tree & both & 0.71 & 0.67 & 0.76 & 0.73 & 0.78 & 0.86 & 0.71 {\scriptsize[0.66, 0.75]} & 1.00 \\
    gpt-6.1-sol · UE code & both & 0.15 & 0.15 & 0.13 & 0.17 & 0.19 & 0.19 & 0.15 {\scriptsize[0.10, 0.21]} & 0.46 \\
    gpt-6-astra · effect tree & both & 0.76 & 0.71 & 0.74 & 0.76 & 0.83 & 0.89 & 0.76 {\scriptsize[0.71, 0.79]} & 1.00 \\
    gpt-6-astra · UE code & both & 0.56 & 0.55 & 0.54 & 0.51 & 0.64 & 0.62 & 0.56 {\scriptsize[0.49, 0.62]} & 0.92 \\
    Qwen3.8-27B (open) · UE code & both & 0.00 & 0.00 & 0.00 & 0.00 & 0.00 & 0.00 & 0.00 {\scriptsize[0.00, 0.00]} & 0.00 \\
    \midrule
    \ours (Qwen3.5-9B + LoRA) & text & 0.19 & 0.11 & 0.20 & 0.23 & 0.31 & 0.31 & 0.17 {\scriptsize[0.13, 0.22]} & 1.00 \\
    \ours (Qwen3.5-9B + LoRA) & both & 0.20 & 0.13 & 0.18 & 0.23 & 0.33 & 0.34 & 0.18 {\scriptsize[0.14, 0.22]} & 1.00 \\
    Retrieval: nearest training tree & text & 0.08 & 0.06 & 0.05 & 0.08 & 0.13 & 0.13 & 0.08 {\scriptsize[0.05, 0.11]} & 1.00 \\
    Retrieval: nearest training tree & both & 0.07 & 0.06 & 0.05 & 0.09 & 0.12 & 0.12 & 0.07 {\scriptsize[0.04, 0.10]} & 1.00 \\
    Qwen3.5-9B without fine-tuning & text & 0.04 & 0.02 & 0.02 & 0.03 & 0.06 & 0.08 & 0.03 {\scriptsize[0.02, 0.05]} & 1.00 \\
    Qwen3.5-9B without fine-tuning & both & 0.02 & 0.00 & 0.00 & 0.03 & 0.04 & 0.06 & 0.02 {\scriptsize[0.01, 0.03]} & 0.99 \\
    \bottomrule
  \end{tabular}}
\end{table*}

\section{Model details}
\label{sec:supp_model}
Two configurations appear in this section. The final model is the one evaluated on \bench (\cref{tab:bench}), in the failure analysis (\cref{tab:failure}), and across engines. The reference configuration, trained without the two targeted batches and without the continuous leaves, is used in \cref{tab:supp_provenance,tab:supp_gtskel,tab:supp_hparams,tab:supp_short} and in the ablations; the two differ by at most 0.014 element F1.

\paragraph{Decoding noise and frame count.}
Greedy decoding varies by about 0.003 (\emph{text}) to 0.017 (\emph{both}) element F1 across GPU types, so smaller differences are not interpreted. Under \emph{both}, 16 frames or native video input instead of 8 frames stay within noise ($+0.008$ / $-0.002$ element F1, intervals containing 0).

\begin{table*}[t]
  \caption{\textbf{Structural results and ablations, full table} (600 held-out trees; a / b are two runs; the ablation rows are paired with the reference configuration). Color and size are bin agreement on the assembled tree and camera columns are errors in meters, all under \emph{text}; without labels no camera line is written, so the template camera is measured. The structured-head row uses the same 600 trees (all 2364: 0.566 / 0.657).}
  \label{tab:supp_holdout_full}
  \centering
  \small
  \setlength{\tabcolsep}{3pt}
  \resizebox{\linewidth}{!}{\begin{tabular}{@{}lccccccc@{}}
    \toprule
    \multirow{2}{*}{Model} & \multicolumn{2}{c}{Element F1} & \multirow{2}{*}{Color} & \multirow{2}{*}{Size} & \multicolumn{3}{c}{Camera error (m)} \\
    \cmidrule(lr){2-3}\cmidrule(lr){6-8}
     & text & both & & & dist. & height & target \\
    \midrule
    Qwen2.5-VL-7B + LoRA (no $x$ / $z$) & 0.609 & 0.682 & -- & -- & -- & -- & -- \\
    Qwen3.5-9B + LoRA (reference, with $x$ / $z$) & 0.624 / 0.636 & 0.703 / 0.692 & 0.42 / 0.42 & 0.81 / 0.78 & 0.46 / 0.48 & 0.20 / 0.22 & 0.17 / 0.18 \\
    \quad without $x$ / $z$ & 0.633 / 0.630 & 0.700 / 0.704 & 0.44 / 0.46 & 0.80 / 0.79 & 0.48 / 0.51 & 0.18 / 0.20 & 0.17 / 0.18 \\
    \quad without $x$ / $z$ and labels & 0.645 / 0.627 & 0.709 / 0.697 & 0.20 / 0.21 & 0.65 / 0.65 & 0.66 / 0.66 & 0.33 / 0.33 & 0.25 / 0.25 \\
    \textbf{Final model} (all D-syn batches, timing / hue leaves) & 0.626 / 0.622 & 0.704 / 0.700 & 0.47 / 0.43 & 0.80 / 0.80 & 0.51 / 0.57 & 0.22 / 0.22 & 0.17 / 0.18 \\
    Structured head (same 600) & 0.569 & 0.657 & -- & -- & -- & -- & -- \\
    \bottomrule
  \end{tabular}}
\end{table*}

\paragraph{DSL format.}
Below is part of a training tree (arrow volley, three elements) written in the DSL of the final model. Vocabulary values are Chinese words in the actual DSL; they are glossed in English here.
{\fontsize{6.1}{7.2}\selectfont
\begin{verbatim}
T s=ring_array i=physical_prop
C d=7.5 h=2.6 y=1.0
E main_form/mesh local id=physical_prop
 ph tr=loop st=False ap=0.1 cl=0.3 su=4.0 di=0.2
 ca mesh li=lit bl=alpha
  pr=cylinder
  te=~
   tf=none de=- ed=- fo=-
  co=1 hu=30
 sp arc_circle ra=burst cn=many
 mo projectile_arc tc=~ re=()
 pl al=0.4 sz=0.85 ex=2.3 ah=0.4 po=horizontal_ring x=0.0 z=0.0
 as False
E support_form/mesh local id=non_subject
 ...
\end{verbatim}
}
\texttt{T} holds main form words and root identity; \texttt{C} holds camera distance, height, and target height (meters); \texttt{E} holds the element key (role / carrier), space, and element identity; \texttt{ph} holds the trigger, a delayed-start flag (\texttt{st}), and the four envelope durations in seconds (appearance, climax, sustain, dissipation); \texttt{ca} and its child lines hold carrier topology, lighting, blend, primitive, technique set, texture family with attributes, and color bin with a hue angle in degrees; \texttt{sp} holds spawn topology, rate, and count bin; \texttt{mo} holds the motion set, time curve, and reveal mode; \texttt{pl} holds low point, unit size, overall extent, high point, pose, and horizontal position ($+x$ is screen left); \texttt{as} says whether a mesh asset is used; an \texttt{S} line for the screen layer appears only when present. Indentation encodes hierarchy, \texttt{\~{}} is an empty set, and \texttt{-} means the element lacks the item. Vocabulary sizes of the 31 element nodes: primitive 55, technique 43, texture family 33, spawn topology 17, motion 17, color bin 16, element identity 19, pose 11, and 2--8 for the rest.

\paragraph{Node list.}
The \textbf{root} holds main form words (25 classes, multi-label), root identity (18 classes, \eg, fire, ice, light energy), and camera (distance, height, target height, in meters). Each \textbf{element} has an element key (role $\times$ carrier, 21 classes) plus 31 nodes covering timing (trigger, delayed-start flag, four envelope durations), carrier (topology, lighting, blend, primitive with 55 classes), appearance (technique set with 43 classes, texture family with 33 classes and its density / edge / shape, color bin with 16 classes and a hue angle), spawning (topology with 17 classes, rate, count bin), motion (motion set with 17 classes, time curve, reveal mode), placement and size (low point, unit size, overall extent, high point, horizontal position $x$ / $z$, pose), and element identity. The \textbf{screen layer} holds post-processing techniques and the trigger time. Nodes form a directed acyclic graph following executor dependencies (\eg, blend depends on carrier and lighting, techniques depend on the primitive, textures depend on techniques). These are the value sets that occur in the training data and therefore differ from the schema enumerations of \cref{sec:supp_schema}: technique keeps the 43 values that occur (the schema lists 49), and the DSL primitive node is the element's form primitive (\eg, disc, hemisphere), not the three-valued billboard primitive of the schema.

\paragraph{Field provenance.}
\Cref{tab:supp_provenance} lists, for every field family of a full tree, whether the value is predicted by the model, copied from the assembly template, derived by a rule, or dropped.

\begin{table}[h]
  \caption{\textbf{Provenance of every field family in an assembled tree} (reference configuration). The final model also writes the four envelope durations and a hue angle, which assembly writes back.}
  \label{tab:supp_provenance}
  \centering
  \small
  \setlength{\tabcolsep}{3pt}
  \resizebox{\linewidth}{!}{\begin{tabular}{@{}p{3.3cm}p{1.9cm}p{4.6cm}@{}}
    \toprule
    Field family & Source & Notes \\
    \midrule
    Element count, role / type, space, element identity & predicted & autoregressive, grammar-restricted to the closed vocabulary \\
    Carrier topology, primitive, technique set, texture family and its three attributes, lighting, blend & predicted (class) & assembly selects training rows by these; the closest row is taken when no row matches the primitive or texture family exactly (\cref{sec:assembly}) \\
    Texture entry index, mesh file, VAT clip & template & copied from the template element (chosen by structural agreement, ties broken by description similarity) \\
    Spawn topology type, rate, count bin & predicted (class) & topology parameters (center, radius, height) copied, then rescaled and translated by the predicted size and position \\
    Motion set, curve mode, reveal mode & predicted (class) & motion parameters (speed, direction, amplitude) copied \\
    Trigger type, starts-on flag & predicted & envelope (appearance, climax, sustain, dissipation, curve, cycle) copied; the screen-layer envelope follows the trigger \\
    Main color & predicted hue bin + rule & hue set by bin; saturation / value kept from the template or taken from the training median; the color ramp follows \\
    Unit size, extent, low / high point, horizontal $x$ / $z$ & predicted (meters) & template geometry rescaled and translated; template values kept where the row's writing cannot be rescaled \\
    Pose & predicted (class) & written back by rule \\
    Camera (distance, height, target height) & predicted (meters) & used for held-out renders; dropped on \bench \\
    Material constants, emission speed / lifetime / gravity & template & touched only by the shell dissolve clamp and the blend prior \\
    Asset index (mesh, point cloud, texture file) & template & statue point cloud replaced by the mannequin; smoke ball removed \\
    Cross-element relations (attachment, spawn, trigger, illumination) & dropped & the DSL has no relation line; 142 of the 315 rendered held-out trees carry 314 edges in ground truth, outputs carry 0; the executor places each element by its own anchor and space \\
    Screen layer (presence, techniques, trigger) & predicted & layer parameters copied; tint from color words in the description \\
    Schema version, effect id & constant & \\
    \bottomrule
  \end{tabular}}
\end{table}

\paragraph{Ground-truth skeleton and assembly.}
\Cref{tab:supp_gtskel} measures what assembly recovers from a ground-truth skeleton $P(T)$ on the 315 rendered held-out trees: for each field family, the fraction of the 1{,}295 matched non-stage elements whose values in that family all equal the ground truth. In the reference configuration, classes survive, while numeric parameters, envelopes, and relations mostly come from templates.

\begin{table}[h]
  \caption{\textbf{Ground-truth skeletons assembled with the same pipeline} (315 rendered held-out trees, 1{,}295 matched elements). Agreement is the fraction of elements whose whole field family equals the ground truth. Reference configuration; the final model also writes the four envelope durations and a hue angle, so its envelope timing is no longer copied from the template. On bin-level labels, the assembled ground-truth skeletons reach 0.964 for the hue bin, 0.968 for the unit-size bin, and 0.986 for correct-side placement.}
  \label{tab:supp_gtskel}
  \centering
  \small
  \setlength{\tabcolsep}{3pt}
  \resizebox{\linewidth}{!}{\begin{tabular}{@{}lcl@{}}
    \toprule
    Field family & Agreement & Note \\
    \midrule
    Carrier topology & 0.999 & \\
    Hue bin & 0.964 & exact color 0.112 \\
    Spawn topology type & 0.949 & topology parameters 0.234 \\
    Asset reference & 0.948 & \\
    Space / ownership & 0.897 & \\
    Lighting / blend & 0.881 & \\
    Motion set & 0.866 & motion parameters 0.240 \\
    Technique set & 0.860 & \\
    Unit size (within 10\%) & 0.827 & \\
    Position (within 0.1\,m) & 0.670 & median error 0.05\,m \\
    Texture entry & 0.619 & \\
    Trigger and start time & 0.614 & \\
    Technique parameters & 0.607 & material constants \\
    Emission rate / count & 0.603 & \\
    Intensity and other appearance constants & 0.418 & \\
    Primitive geometry constants & 0.345 & \\
    Envelope timing & 0.000 & copied; sustain error 0.97\,s \\
    Cross-element relations & 0 / 314 & edges reproduced \\
    Camera (all three values) & 123 / 315 & trees \\
    \bottomrule
  \end{tabular}}
\end{table}

\paragraph{Training and decoding.}
The final model is Qwen3.5-9B + LoRA ($r{=}64$, 5 epochs), one per condition, with horizontal position, envelope durations, and a hue angle in the DSL. The ablations were run on the \emph{reference configuration}: the same recipe with fewer D-syn trees and without the continuous leaves (12{,}267 trees), each ablation changing one variable against it (\cref{tab:supp_hparams}). On the same 600 held-out trees the final model and the reference configuration differ by $-0.014$ to $+0.008$ element F1 over two seeds and both conditions (every interval contains 0), so we expect the ablations to transfer. Generation stops at 1600 new tokens; an output that hits the limit is regenerated once with 2600. On the 630 held-out trees (315 per condition), 630 / 630 parse and are schema-valid (1 \emph{text} tree after regeneration), with no element dropped for lack of a candidate; on the 486 benchmark prompts, 486 / 486 parse and are valid. Compilation, rendering, and degradation are reported from render logs in \cref{sec:supp_impl}.

\begin{table}[h]
  \caption{Training and decoding settings (reference configuration; the final model differs only in the training rows and the two continuous leaves).}
  \label{tab:supp_hparams}
  \centering
  \small
  \setlength{\tabcolsep}{3pt}
  \begin{tabular}{@{}lp{5.6cm}@{}}
    \toprule
    Item & Value \\
    \midrule
    Backbone & Qwen3.5-9B (control: Qwen2.5-VL-7B-Instruct) \\
    LoRA & $r{=}64$, $\alpha{=}128$; on attention q / k / v / o, MLP gate / up / down, linear attention in\_proj\_qkv / in\_proj\_z / out\_proj; 160.4M trainable parameters \\
    Optimization & lr $10^{-4}$, 3\% warm-up then cosine decay; about 32 samples per step; 32{,}768 tokens per micro-batch; gradient checkpointing \\
    Epochs & 5 (reference configuration: 1698 steps for \emph{text}, 2038 for \emph{both}; without $x$ / $z$: 1695 / 2078) \\
    Training data & 12{,}267 trees in the reference configuration (12{,}418 exported trees, 1{,}098 D0 / D1 and 11{,}320 D-syn, minus the 151 trees of one baked fluid-blob family whose renders were unreliable, which is also dropped from the assembly library; 8 of these 151 are D0 / D1, so both configurations train on the same 1{,}090 seed and perturbed trees); 14{,}064 in the final model (1{,}090 D0 / D1 and 12{,}974 D-syn); each with a long description (100--140 characters) and a short prompt that replaces it with probability 0.2; D0 / D1 seeds up-sampled by D-syn row count, at most 3$\times$ \\
    \emph{both} & 8 frames at $384{\times}384$, 144 visual tokens each; text only with probability 0.3 during training \\
    Loss weights & formatting 0.2, values 1, hard nodes 2, separators 1 \\
    Decoding & greedy; XGrammar constraint; at most 1600 new tokens, one regeneration with 2600 on overflow \\
    Hardware & single GPU; \emph{text} 5 epochs: about 8.5 h on A100, 6.5 h on H100; \emph{both} 5 epochs: about 14.5 h on H100, 21 h on A100 \\
    Inference & about 10 min to generate 600 held-out trees (\emph{text}, one GPU, batch 64); assembly about 6 min \\
    \bottomrule
  \end{tabular}
\end{table}

\paragraph{Frame input.}
Under \emph{both}, 8 frames are sampled evenly from the reference video ($384{\times}384$, 144 visual tokens each) and dropped with probability 0.3 during training. Frames mainly raise precision: on the 600 held-out trees, the reference configuration's precision rises from 0.625 to 0.710 and its recall from 0.636 to 0.696 (means over runs). The model uses the content of the frames but not their order. On the 315 rendered held-out trees, mismatched frames lower element F1 from 0.747 to 0.592 and color-bin accuracy from 0.66 to 0.34, whereas reversed frames change element F1 by less than 0.01, so the model does not use frame order, and timing must come from the description.

\paragraph{Weighted loss.}
Most DSL tokens are formatting, while the hard part is a few node decisions, so the cross-entropy is weighted by token type and normalized per optimization step, $\mathcal{L} = -\sum_t w_t \log p_t / \sum_t w_t$, with weight 0.2 for formatting, 1 for values and separators, and 2 for hard nodes. A token takes the highest weight among the characters it covers, and every token of a multi-token value has the same weight, so long values count in proportion to their token count. Hard nodes are the primitive, texture family, the four placement / size leaves, color bin, pose, technique set, element identity, main form words, root identity, the delayed-start flag, spawn topology, and element role / type.

\paragraph{Assembly constraints.}
Assembly applies the following deterministic constraints:
\begin{itemize}
  \item \textbf{Flicker}: remove flicker techniques when the description has no flicker words.
  \item \textbf{Form}: a main element written as a rune glyph without rune words becomes a thin ring; flow along a spline is removed without path words.
  \item \textbf{Screen layer}: align the trigger time with the main element's envelope and take the tint from color words in the description.
  \item \textbf{Vertical placement}: when a vertical column's low point is about 0, place its base on the ground from the high point; lift elements whose emitter center is below ground.
  \item \textbf{Shell}: when the main element is a sphere / hemisphere / dome and the description has words like ``shield'' or ``bubble'', switch to opaque blending; without words like ``dissolve'', ``shatter'', or ``holes'', clamp dissolve to 0.1.
  \item \textbf{Blend prior}: switch an assembled additive element back to alpha when at least 70\% of same-type training elements (same carrier, primitive, texture class, and technique set; at least 30 of them) use alpha.
  \item \textbf{Color saturation}: when changing hue by color bin, keep achromatic end colors (\eg, a white core) achromatic, and take saturation and value from the training median of the same hue bin and role.
  \item \textbf{Assets}: when a template brings in an asset absent from the description (a statue point cloud or a six-way-lit smoke ball), replace it with the standard mannequin, or drop the smoke ball and use a smoke texture.
  \item \textbf{Envelope flicker}: when the description has no flicker words, replace a flicker envelope curve with ease-out.
  \item \textbf{Screen-layer line}: when the DSL has no screen-layer line, insert one from the screen-layer classifier described below (presence probability above 0.5) or, failing that, from a whole-screen phrase (``the whole frame'', ``the camera'') together with an effect word (shake, flash white, desaturate, \etc); a screen line written by the model is kept.
  \item \textbf{Line segments}: when the pose is vertical but the template line segment spans less vertically than horizontally, stand the segment up between the predicted low and high points.
\end{itemize}

\paragraph{Assembly details.}
Assembly then selects, for each predicted element, a template from the training set's element rows. Candidates are all rows with the same role and type; a row scores the number of agreeing structural fields (of 13) plus 100 for a matching texture family and 100 for a matching primitive, so an exact match wins when one exists and the best partial match is taken otherwise (on the 315 rendered held-out trees, 1 element relaxes the primitive and 2 the texture family; on the 486 benchmark prompts, 5 and 1); ties go to the row whose source description is closest to the input under bge-m3 cosine similarity. A (role, type) pair missing from the seed rows falls back to the full library; no element was dropped. The template is rewritten with the predicted numeric leaves (size, height, horizontal position), color, and camera, yielding a schema-valid element. Assembly is fixed code that reads only training rows and never sees test ground truth. The final \emph{text} model writes the screen-layer line for none of the 70 held-out trees that have one (\emph{both}: 12) and for none of the 486 benchmark prompts; across training variants the count varies between 0 and 30, because screen layers occur in only 2.9\% of training rows, so this layer cannot be left to the LLM. The classifier is therefore a component of the system: a 2.05M-parameter head (two Transformer encoder layers over frozen bge-m3 text tokens, plus frozen DINOv2 frame tokens under \emph{both}; four outputs: presence, technique multi-label, trigger, and onset) trained on the training rows only (417 of them carry a screen layer), with the epoch chosen on the family hold-out; it never sees benchmark prompts, frames, or renders. When it predicts no layer, a keyword rule over generic full-screen phrases fills in.  With the classifier, tree-level recall reaches 0.85 (\emph{text}) and 0.91 (\emph{both}) on the 174 combination hold-out trees, which played no role in epoch selection and are therefore the clean test of the classifier. On all 315 rendered held-out trees, which also contain the family hold-out used for epoch selection, it rises from 0.00 to 0.83 (\emph{text}) and from 0.17 to 0.89 (\emph{both}) at precision 1.00, with element F1 and appearance labels unchanged. 

\paragraph{Shorter inputs.}
The reference configuration (\emph{text}, two seeds, the same 600 held-out trees) is given three shorter forms of the input; generation, assembly settings, and matching are unchanged, and description-dependent constraints read the same shorter input. The benchmark-style prompt is the short-prompt style used in training (probability 0.2) and for the short prompts of \bench, whereas the main results use the long prompts; the first half of the long description keeps appearance and drops timing and motion.

\begin{table*}[t]
  \caption{\textbf{Shorter inputs} (reference configuration, \emph{text}, 600 held-out trees, two seeds). Chars is the median length in Chinese characters; color, size, and high point are bin agreement on the assembled tree; Horiz.\ is the median horizontal distance to matched ground-truth elements.}
  \label{tab:supp_short}
  \centering
  \small
  \setlength{\tabcolsep}{2.5pt}
  \begin{tabular}{@{}lcccccc@{}}
    \toprule
    Input & Chars & Element F1 & Color & Size & High pt. & Horiz. (m) \\
    \midrule
    Long description (reference) & 126 & 0.624 / 0.636 & 0.42 / 0.42 & 0.81 / 0.78 & 0.69 / 0.68 & 0.10 / 0.10 \\
    Benchmark-style prompt & 61 & 0.573 / 0.558 & 0.37 / 0.36 & 0.73 / 0.70 & 0.66 / 0.63 & 0.15 / 0.20 \\
    First half of long description & 54 & 0.486 / 0.485 & 0.36 / 0.35 & 0.78 / 0.80 & 0.68 / 0.66 & 0.14 / 0.10 \\
    One-sentence request & 19 & 0.521 / 0.516 & 0.33 / 0.33 & 0.63 / 0.63 & 0.56 / 0.56 & 0.36 / 0.35 \\
    \bottomrule
  \end{tabular}
\end{table*}

The benchmark-style prompt loses 0.05--0.08 element F1 and the one-sentence request about 0.11; outputs still all parse. Length is not the deciding factor: the first half of the long description is longer than the one-sentence request yet scores lower, because it omits the later parts (recall 0.49 vs.\ 0.64 with the full description). The model mainly writes the parts the input mentions. On the 486 \bench prompts, which have no ground-truth trees, 485 short prompts and 483 long prompts parse within the 1600-token limit for this configuration, before the single regeneration at 2600 tokens.

\paragraph{Additional ablations.}
\textbf{Placement and labels, details.} Without $x$ / $z$, the median horizontal distance between matched elements is 0.40\,m under \emph{text} (two seeds); with them it is 0.10\,m, the share within 0.5\,m rises from 0.60 to 0.74, and correct-side placement from 0.45 / 0.49 to 0.65 / 0.66. Under \emph{text}, adding $x$ / $z$ gives paired differences of $-0.009$ / $+0.006$ for the two seeds and removing labels $+0.013$ / $-0.002$, all intervals containing 0. Under \emph{both}, element F1 with $x$ / $z$ is 0.703 / 0.692 vs.\ 0.700 / 0.704 (paired differences $+0.003$ / $-0.012$) and correct-side placement rises from 0.46--0.47 to 0.79; without labels, element F1 is 0.709 / 0.697 and color-bin accuracy drops from 0.63 / 0.64 to 0.23 / 0.22. \textbf{Data scale.} Training the same configuration on D0 + D1 only (1{,}098 trees, no D-syn) gives element F1 0.426 / 0.404 (\emph{text}, two seeds) and 0.466 / 0.458 (\emph{both}) after 5 epochs, and 0.455 / 0.502 after 30 epochs, against 0.624 / 0.636 and 0.703 / 0.692 with D-syn (paired differences $+0.17$ to $+0.24$, all intervals excluding 0). Without D-syn the model writes too many elements (2.7k--3.3k predicted for 2{,}422 ground-truth elements, precision 0.35--0.47); color-bin accuracy is 0.29 / 0.40 versus 0.42 / 0.64, and correct-side placement 0.19 / 0.28 versus 0.65 / 0.79. \textbf{By hold-out type.} On the 315 rendered trees, the reference configuration reaches element F1 0.656 on the family hold-out and 0.694 on the combination hold-out (\emph{text}; 0.745 / 0.747 under \emph{both}), and the final model 0.631 / 0.708 (\emph{text}) and 0.725 / 0.767 (\emph{both}); the nearest-neighbor baseline reaches 0.460 / 0.527 and the untuned model 0.147 / 0.152. Pooled over all 315 trees under \emph{text}, element F1 is 0.67 for the final model, 0.50 for the nearest training tree, and 0.15 for the untuned backbone; these are the numbers quoted in the main text, and they differ from \cref{tab:holdout}, which uses the 600-tree set. The final model's color-bin accuracy is 0.52 and its correct-side placement 0.77, against 0.28 and 0.41 for the nearest training tree. \textbf{Retrieval and untuned baselines under \emph{both}.} With the reference frames added to the retrieval key (DINOv2 frame features concatenated with bge-m3 text features), the nearest training tree reaches 0.562 (color bin 0.28, correct side 0.48) and the untuned model with 8 frames 0.155, against 0.747 for the reference configuration (0.749 for the final model).

\paragraph{Continuous timing and hue leaves.}
Envelope timing is otherwise copied from templates, and color is a 16-way hue bin. Writing the four envelope durations (seconds) and a hue angle as extra leaves, which assembly writes back, lowers the median sustain error from 1.04--1.06\,s to 0.74--0.83\,s and the median hue error from 19--20$^\circ$ to 15$^\circ$ (\emph{text}) and from 10--11$^\circ$ to 6--7$^\circ$ (\emph{both}) over two seeds, while element F1 stays within $[-0.010, +0.012]$ with every interval containing 0; variants with a single leaf move only their own error (\cref{tab:supp_envhue}). The final model, which uses both leaves, gives on the same 600 trees sustain errors of 0.81 / 0.78\,s and hue errors of 16$^\circ$ / 7$^\circ$ (\emph{text} / \emph{both}), against 1.04 / 1.06\,s and 19$^\circ$ / 11$^\circ$ for the reference configuration. \Cref{tab:supp_envhue} lists all eight runs. Errors are medians of absolute errors on matched elements (envelope sustain in seconds, main-color hue angle in degrees). The hue angle mainly helps within a bin (share within 15$^\circ$: 0.41 $\rightarrow$ 0.50 under \emph{text}, 0.64 $\rightarrow$ 0.73 under \emph{both}); cross-bin errors from ambiguous color words remain. Only a third of the elements reach a sustain error below 0.5\,s, because many descriptions do not state durations precisely.

\begin{table*}[t]
  \caption{\textbf{Continuous envelope and hue leaves} (600 held-out trees). $\Delta$ element F1 is paired against the same-seed model without the leaves, whose F1 is in parentheses; hue bin is bin agreement on the assembled tree; sustain and hue are median absolute errors.}
  \label{tab:supp_envhue}
  \centering
  \small
  \setlength{\tabcolsep}{3pt}
  \begin{tabular}{@{}llcccc@{}}
    \toprule
    Condition, seed & Leaves added & $\Delta$ element F1 & Hue bin & Sustain (s) & Hue ($^\circ$) \\
    \midrule
    text, 42 & none (0.624) & -- & 0.421 & 1.04 & 19 \\
     & envelope + hue & $+0.001$ $[-0.014, +0.016]$ & 0.462 & 0.81 & 15 \\
     & envelope & $+0.012$ $[-0.003, +0.028]$ & 0.431 & 0.78 & 20 \\
     & hue & $+0.011$ $[-0.004, +0.026]$ & 0.459 & 1.09 & 16 \\
    text, 43 & none (0.636) & -- & 0.424 & 1.06 & 20 \\
     & envelope + hue & $-0.010$ $[-0.027, +0.007]$ & 0.475 & 0.83 & 15 \\
    both, 42 & none (0.703) & -- & 0.635 & 1.06 & 11 \\
     & envelope + hue & $-0.006$ $[-0.021, +0.009]$ & 0.660 & 0.74 & 7 \\
     & envelope & $0.000$ $[-0.017, +0.015]$ & 0.629 & 0.74 & 11 \\
     & hue & $-0.006$ $[-0.022, +0.010]$ & 0.663 & 1.02 & 6 \\
    both, 43 & none (0.692) & -- & 0.660 & 1.04 & 10 \\
     & envelope + hue & $+0.003$ $[-0.014, +0.018]$ & 0.668 & 0.74 & 6 \\
    \bottomrule
  \end{tabular}
\end{table*}

\paragraph{A separate leaf head.}
We also tried predicting the continuous leaves with a head outside the LoRA, conditioned on the element skeleton and either the bge-m3 description embedding or the frozen LoRA's last hidden state at the placement line (4{,}096-d): a regression MLP, and a rectified-flow head~\cite{liu2023flow,lipman2023flow} with 32 Euler steps. On the 1{,}745 elements of the LoRA's own generated skeletons that match ground truth (600 held-out trees, \emph{text}), both heads lose to the numeric tokens the LoRA writes (\cref{tab:supp_leafhead}). The leaf distribution is multimodal: the best of eight flow samples is far more accurate, but a single sample is worse than regression and the mean of eight equals it. Without a selector the flow head brings no gain; sampling numeric tokens during decoding and selecting with renders or reference frames is the more direct next step.

\begin{table}[h]
  \caption{\textbf{Separate leaf heads vs.\ the LoRA's numeric tokens} (bin agreement on 1{,}745 matched elements of generated skeletons, \emph{text}; heads conditioned on the LoRA hidden state; side is correct-side placement). The best-of-8 row picks the sample closest to the ground truth and is an upper bound, not a usable prediction.}
  \label{tab:supp_leafhead}
  \centering
  \small
  \setlength{\tabcolsep}{3pt}
  \begin{tabular}{@{}lccccc@{}}
    \toprule
    Leaf predictor & Size & Extent & Low pt. & High pt. & Side \\
    \midrule
    LoRA numeric tokens & 0.71 & 0.71 & 0.65 & 0.56 & 0.59 \\
    Regression head & 0.53 & 0.64 & 0.52 & 0.46 & 0.33 \\
    Flow head, 1 sample & 0.49 & 0.58 & 0.49 & 0.40 & 0.42 \\
    Flow head, mean of 8 & 0.54 & 0.61 & 0.54 & 0.45 & 0.32 \\
    Flow head, best of 8 (oracle) & 0.78 & 0.82 & 0.80 & 0.73 & 0.88 \\
    \bottomrule
  \end{tabular}
\end{table}

\begin{figure}[t]
  \centering
  \includegraphics[width=0.85\linewidth]{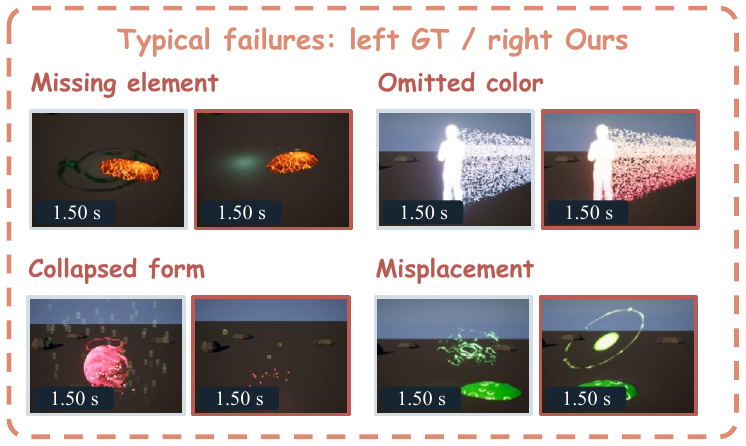}
  \caption{\textbf{Typical failures} (left ground truth, right \ours): missing element, omitted color, collapsed form, and misplacement.}
  \label{fig:failures}
\end{figure}

\begin{table}[t]
  \caption{\textbf{Failure types on the 315 rendered held-out trees} (final model, \emph{text} / \emph{both}; the misplacement row is measured on the configuration without horizontal position and is what $x$ / $z$ fixes).}
  \label{tab:failure}
  \centering
  \small
  \setlength{\tabcolsep}{3pt}
  \begin{tabular}{@{}p{1.85cm}p{2.2cm}p{3.5cm}@{}}
    \toprule
    Type & Scale (text / both) & Cause \\
    \midrule
    Missing element & element recall 0.67 / 0.74 & the largest structural gap; most failing trees have fewer elements than GT \\
    Omitted color & 5.9\% / 5.7\% of elements & no color written; assembly keeps the template color, mostly orange fire \\
    Collapsed form & 19 / 19 of 88 shell / pillar trees & a shell or pillar predicted as a flat hoop, disc, or arc; volume vs.\ ``ring'' is often ambiguous in descriptions \\
    Misplacement & 75\% centered without $x$ / $z$ & no horizontal position in the DSL; fixed by adding $x$ / $z$ \\
    \bottomrule
  \end{tabular}
\end{table}

\section{Structured prediction head}
\label{sec:supp_treehead}
The front end is frozen: bge-m3~\cite{chen2024m3} text tokens and DINOv2~\cite{oquab2024dinov2} patch tokens from 8 frames pass through a 2-layer self-attention encoder so that text and images attend to each other. At the element level, 12 slot queries go through a 3-layer decoder and are matched to ground-truth elements with Hungarian matching~\cite{carion2020end}; every layer has prediction heads (deep supervision), and noised ground-truth elements serve as denoising queries during training~\cite{li2022dn}. At the node level, each element's nodes are trained with masking (a random subset is revealed, the rest predicted, and only ancestors are visible); at inference, elements are produced at once and nodes are decoded over $T$ rounds, revealing a confident batch each round~\cite{chang2022maskgit}.

Auxiliary label heads come in two kinds. Tree-level heads read the mean of the encoder outputs to predict main form words, root identity, element count, and camera, each with loss weight 0.3; the screen-layer head has weight 2 because only 2.9\% of trees have a screen layer. Element-level color bin, pose, size / height / count bins, element identity, and texture attributes are added as extra nodes, and assembly rewrites templates with their predictions. We train for 30 epochs; under \emph{both}, images are dropped with probability 0.3 and text with 0.1; each sample has all nodes set to unknown with probability 0.3 so that the first decoding round is practiced during training. On all 2364 held-out trees, its element F1 is 0.566 (\emph{text}) / 0.657 (\emph{both}), and on the same 600 trees it trails the LoRA by 0.06 / 0.04 (\cref{tab:holdout}). Against the Qwen2.5-VL-7B LoRA of \cref{tab:supp_holdout_full} on all 2364 held-out trees, the gap lies in the main element: the head recovers it in 0.67 / 0.72 of the trees against 0.72 / 0.76, and its first main form word is correct in 0.71 / 0.67 against 0.82 / 0.84 (\emph{text} / \emph{both}); its slots tend to fill with the same element type, whereas the LLM writes elements one at a time; for data scale, adding D-syn raises its part-level accuracy (\emph{text}) from 0.506 to 0.607.

\section{Experimental details}
\label{sec:supp_impl}
\paragraph{Stage and renders.}
All UE renders use one project in UE 5.7 with a fixed stage map: a neutral ground plane, the standard mannequin (1.75\,m) standing at the origin and facing $+y$ (screen left), and the stage props required by a prompt. The stage camera is placed 4.2\,m from the look-at point along $+x$ at a height of 2.3\,m and looks at a point 0.8\,m above the origin; on \bench every participant, \ours included, is filmed by this camera (camera parameters written in trees are dropped before rendering); \ours uses the camera it predicts (the \texttt{C} line) only for held-out trees (ground truth for the held-out reference). Re-rendering the small-set outputs of \ours with the predicted camera instead (both conditions, with and without the assembly constraints) changes checklist accuracy by $-0.005$ to $+0.018$ (paired over 144 (\emph{text}) and 143 (\emph{both}) prompts, every interval containing 0), so the camera protocol has no measurable effect on \cref{tab:bench}. Each video is 768$\times$768, 30\,fps, 90 frames (3\,s), rendered through the Movie Render Queue. Renders run on two machines, a Windows PC and an Apple-silicon Mac, with the same project, stage map, executor, and render settings; some rows combine renders from both machines, and one editor instance runs at a time per machine. The checklist judges receive the video; the subjective judge receives 8 evenly spaced frames.

\paragraph{Participants and judges.}
Claude Opus 5.5 is accessed through the Claude Code CLI, gpt-6.1-sol and gpt-6-astra through the Codex CLI, Kimi k3 through an API, and GLM-5.3-flash through the Claude Code CLI as a native agent; the open Qwen3.8-27B runs from its released weights without fine-tuning; tracks that call a model API directly use sampling temperature 0.7, whereas the Claude Code and Codex CLIs do not expose a temperature and run with their defaults; all tracks use three rounds (or at most three previews for native agents), a 900\,s request timeout, and a 7{,}200\,s session timeout for native agents. Each system answers each prompt once, so the tables report no spread over repeated runs, and their intervals cover only the sampling of prompts. Checklist judges are qwen3.6-plus and MiniMax-M3, called through their APIs at temperature 0; the subjective column is judged by Claude Opus 5.5 through Claude Code. In the effect-tree and UE-code tracks, ``called directly'' means that our pipeline sends one request per round and renders the result; for Opus 5.5 this request goes through the Claude Code CLI in non-interactive mode, whereas in the native-agent tracks the product runs its own loop with its file tools. Training hardware is listed in \cref{tab:supp_hparams}. As noted in \cref{sec:exp_repr}, the specification given to the agents also lets a carrier take a short shader snippet that rewrites its own emissive color and opacity. The snippet stays within the tree: it reads only the inputs the executor provides for that carrier (texture coordinates, time, masks, and a Fresnel term), so it cannot move vertices or read world position, scene depth, or other elements, and the fine-tuned model, whose schema has no such field, does not use it. Nearly all agent-written trees use it on some of their elements (about two thirds to four fifths of the elements, depending on the model).

\paragraph{Judges in the main table.}
Each video is judged once by Qwen and once by MiniMax. Each judge's checklist accuracy follows \cref{eq:acc} over all prompts, with undelivered prompts scored 0, and the two averages are then averaged; a delivered video for which one judge returned no verdict is missing from that judge only. Against the two-judge average, the MiniMax score alone is up to 0.10 lower for Opus (\emph{text} / \emph{both}: 0.68 / 0.74 with trees, 0.69 / 0.77 with UE code; 0.67 for the native agent under \emph{text}) and 0.02 higher for \ours. Intervals are in \cref{tab:supp_bench}. The secondary analyses (cross-engine scores, prompts outside the small set, and reproductions of artist-made effects) use MiniMax alone to save judging cost.

\paragraph{Notes on the main table.}
In \cref{tab:bench} the \emph{both} setting has 143 prompts, because one prompt has no reference video. The untuned backbone is given three example trees and decodes under the same grammar and assembly as \ours, which is why it delivers nearly every prompt (1.00 under \emph{text}, 0.99 under \emph{both}). In the rows of \cref{tab:bench}, Qwen returned no verdict for at most 11 of the delivered videos and MiniMax for at most 5.

\paragraph{Executability on \bench.}
Executability is the fraction of deliveries that compile in the engine and produce a video; grammar-constrained decoding only guarantees that outputs parse, and compilation, rendering, and degradation are checked separately. \ours delivers every prompt (486 / 486 under \emph{text}, 143 / 143 under \emph{both}), and one prompt degrades (an unsupported signed-distance-field (SDF) node). The degradation report covers unsupported nodes and techniques and missing assets. Parameter values that a carrier does not use under the executor's mapping, such as a motion block on a point light, whose brightness follows only the envelope, are not degradations: they are determined by the tree alone, the UE and Godot executors treat them identically, and the Godot executor lists them separately (795 over the 486 \bench trees of \ours). On the 630 held-out trees every output parses, is schema-valid, compiles and renders; 3 (\emph{text}) and 4 (\emph{both}) of the final model's trees report a degradation because two assets they reference (a six-way smoke texture set and an SDF volume) were absent from the machine that rendered them, and the reference configuration, rendered with these assets present, reports none. Parsing is guaranteed by the grammar constraint, and assembly always returns a complete tree, so the untuned backbone also delivers nearly every prompt.

\paragraph{Paired differences on \bench.}
Fine-tuning is what lifts the score: \ours is above delivering the nearest training tree by $+0.09$ $[+0.06, +0.13]$ (\emph{text}) and $+0.11$ $[+0.07, +0.15]$ (\emph{both}) and above the untuned backbone by $+0.14$ / $+0.16$ (paired differences), and its subjective style score (1.51 on 1--4 over the 144 small-set prompts, \emph{text}) is also above both (1.27, 1.14, each averaged over the videos the judge scored; \cref{sec:supp_bench}).

\paragraph{Tree, UE code, and native agent.}
Writing a tree matches writing engine code in quality, in a fraction of the time and with higher executability. The Opus rows of \cref{tab:bench} differ only in the form of delivery. (i) Quality is on par. Under \emph{text} the tree scores 0.75 and UE code 0.74 (paired difference over 144 prompts $+0.01$, 95\% CI $[-0.04, +0.06]$), and the native agent scores 0.77 ($-0.02$, $[-0.07, +0.03]$); under \emph{both}, the tree scores 0.75 against 0.77 for UE code ($-0.03$, $[-0.09, +0.03]$). Subjective style consistency, judged by Opus 5.5 on a 1--4 scale, is slightly lower for trees (2.18, against 2.40 for UE code and 2.32 for the native agent). (ii) Time: the median model time per prompt is 3.5 minutes with trees, against 12.2 with UE code and 13.3 for the native agent; for gpt-6.1-sol the three medians are 2.4, 9.8, and 10.0 minutes. (iii) Executability: Opus delivers all 144 videos with trees and 141 with code; sol delivers 100\% vs.\ 68\% under \emph{text} and 100\% vs.\ 46\% under \emph{both}; Kimi k3 delivers 99\% vs.\ 19\%. For Opus 5.5 the representation reaches the same checklist accuracy faster and more reliably; for gpt-6.1-sol it is also more accurate than its UE code and its native agent (paired differences $+0.40$ and $+0.11$, both intervals above zero), and so is gpt-6-astra, whose trees are above its native agent by $+0.18$ $[+0.10, +0.25]$ under \emph{text} and above its UE code by $+0.20$ $[+0.13, +0.27]$ under \emph{both}. As a delivery interface, the tree matches the other forms in checklist accuracy while being faster and more reliable. How far it reaches in appearance is measured against artist-made originals: on 26 tutorial and production-pack effects reproduced from their original systems, trees score 0.07--0.09 lower than the native agent, a difference measured with one judge on 10 and 16 effects, and the frames show the gap in material code rather than in layout or timing (\cref{sec:supp_tutref}).

\section{Cross-engine details}
\label{sec:supp_crossengine}
\begin{figure}[t]
  \centering
  \includegraphics[width=0.8\linewidth]{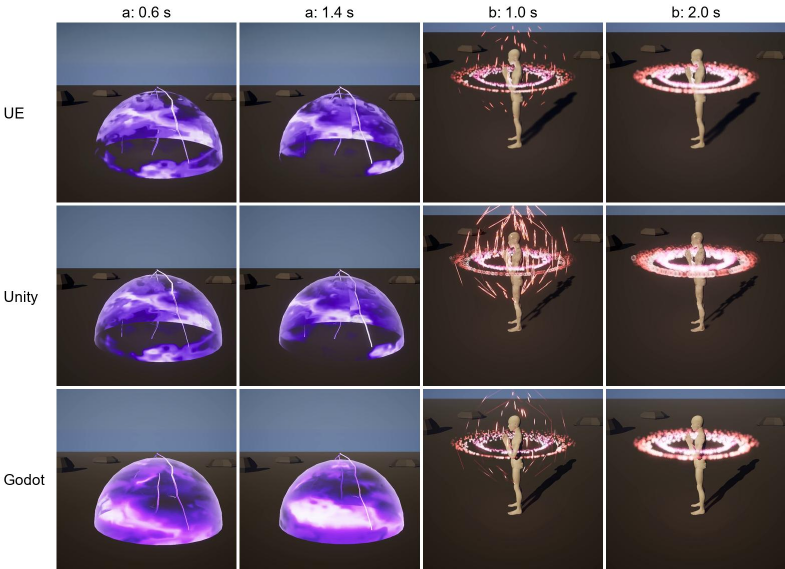}
  \caption{\textbf{One tree, three engines.} Two trees predicted by \ours for \bench prompts, compiled by the UE, Unity, and Godot executors on matched stages (same camera, character, and lighting). (a) a translucent violet dome with light streaks flowing up its surface; (b) two orbiting rings with a spark burst.}
  \label{fig:xengine}
\end{figure}

Experiments use the UE executor only; the Unity and Godot executors compile the same trees (\cref{fig:xengine}). Both render on stages matched to UE: the same mannequin, pillars, and props at the same positions, the camera predicted in the tree (cross-engine renders and the basic score below use the tree camera in all three engines, so they are compared only among engines), and a screen layer reproducing the UE post-process techniques. On the 486 \bench trees of \ours, the Godot executor reports 58 approximations, all documented: baked fluid caches replayed as vertex animation and Epic Niagara templates (\eg, smoke) replaced by flipbooks. For a basic score, the 144 small-set trees of the final model (text condition) are compiled by all three executors and judged under the protocol of \cref{tab:bench} (all 144 small-set prompts, MiniMax judge, undelivered counted as 0): UE 0.19, Unity 0.16, Godot 0.20; the paired differences to UE are $-0.03$ $[-0.07, +0.01]$ for Unity and $+0.01$ $[-0.02, +0.05]$ for Godot (95\% bootstrap intervals over prompts). Unity compiles 143 of the 144 trees (the exception is a baked-fluid tree whose carrier has no Unity counterpart) and reports 7 degradations, all one screen-layer placement its executor does not implement; Godot compiles all 144 and reports 11 degradations, all Epic Niagara templates (smoke, small explosion) replaced by flipbooks. The tree files are identical across engines; only absolute asset paths are remapped to the local workspace. Unity's smoke templates are weaker than UE's, so smoke-heavy prompts differ most.

\section{Reproducing tutorial and production effects}
\label{sec:supp_tutref}
\begin{figure*}[t]
  \centering
  \includegraphics[width=\textwidth]{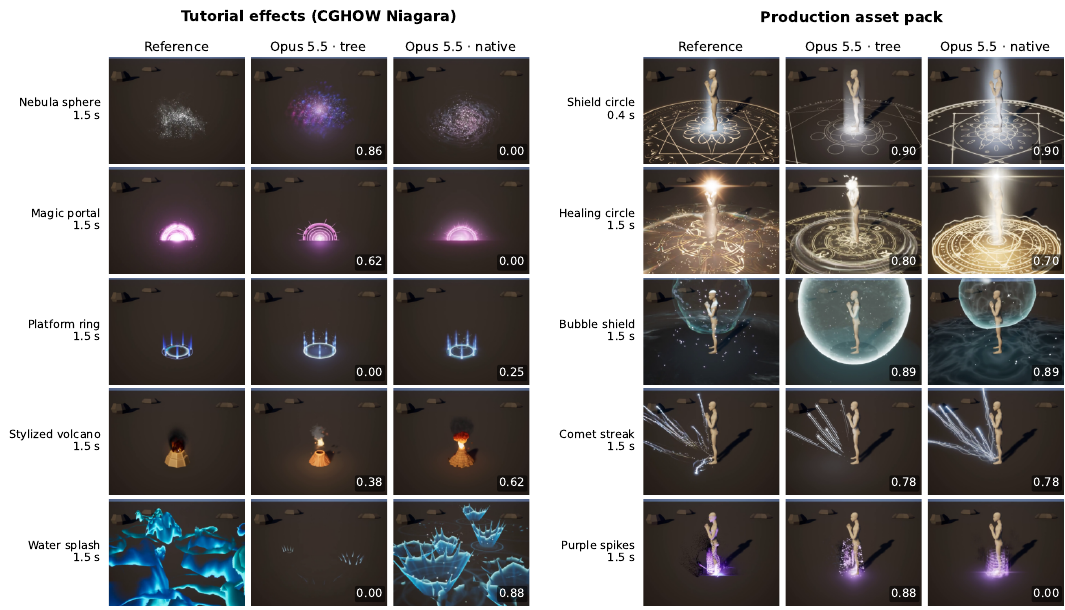}
  \caption{\textbf{Reproducing tutorial and production effects.} Five tutorial effects (left) and five production-pack effects (right); each row shows the original system on the \bench stage, the Opus 5.5 effect tree and the Opus 5.5 native agent at the same time stamp, and the number in each cell is the MiniMax checklist score of that video, and every 0.00 in the figure is a gate decision, \ie, the judge did not accept the subject or the category. The rows are selected effects and are not representative of \cref{tab:supp_tutref}, where the native agent is ahead on 11 of the 26 effects; the bubble shield shows a difference the checklist misses (the native agent reproduces the refraction, the tree does not), and the other cases are discussed in the text.}
  \label{fig:tutref}
\end{figure*}

\bench prompts have no reference implementation, so \cref{sec:exp_repr} compares the two forms of delivery only against each other. The reference videos of its \emph{both} setting are also generated by a video model. As a check against effects made by people, with reference frames taken from the artists' own effects, we take 26 effects that come with an engine implementation: 10 CGHOW Niagara tutorial effects (the original tutorial systems; D0 contains our hand-made reproductions of them, and the frontier model is not fine-tuned on either) and 16 systems from a commercial UE5 fantasy effect pack. The pack is not in any training set, and both tracks run in the same UE project. Each original system is placed on the \bench stage and rendered for 3\,s as the reference; a prompt and checklist are written for it under the \bench rules; and Opus 5.5 reproduces it from the prompt and 8 reference frames (the \emph{both} condition), either as an effect tree (the same specification and executor as the effect-tree row of \cref{tab:bench}, with up to three rounds against its own renders) or as a native UE agent. Both tracks deliver all 26 videos and the tree track reports no degradation. One judge (MiniMax) scores the videos with the protocol of \cref{sec:supp_bench} (\cref{tab:supp_tutref}); with 10--16 prompts and a single judge the numbers are indicative only, and the appearance gate is strict (a projectile flying in the wrong direction zeroes the prompt; six of the seven tutorial zeros are gate decisions rather than missing parts), so we read them together with the frames (\cref{fig:tutref}).

Trees trail the native agent by 0.07 (tutorials) and 0.09 (production pack), and the gap lies in what the executor makes of a vocabulary entry, not in structure or timing. Layout, element set and timing are reproduced in both forms (orbiting cards, portal, platform ring, volcano, black-sphere flare, constellation, lightning ball); the native agent is ahead where the original relies on material code, which it can write directly: refraction (the bubble shield becomes an opaque white sphere under the executor's Fresnel and distortion templates), volumetric fire and dark smoke layers (the area explosion loses its orange fire and its debris become uniform cubes), cloth-like veils (the magic-circle veil becomes a tiled card), per-element exposure (the cyan pillar over-exposes to white) and mesh detail (sword blades, water crowns). Four further tutorial systems render nearly empty on our stage (two need a fluid plugin, two a blueprint trigger), so they give no reference frames and are not counted.

\begin{table}[h]
  \caption{\textbf{Reproducing effects from their original systems.} MiniMax checklist score (undelivered or gated prompts count 0), one judge, \emph{both} condition; the last column counts prompts by the sign of the per-prompt difference.}
  \label{tab:supp_tutref}
  \centering
  \small
  \setlength{\tabcolsep}{4pt}
  \resizebox{\linewidth}{!}{\begin{tabular}{@{}lcccc@{}}
    \toprule
    Set & $n$ & Opus · tree & Opus · native & tree $>$ / $=$ / $<$ native \\
    \midrule
    Tutorial effects & 10 & 0.39 & 0.46 & 3 / 3 / 4 \\
    Production pack & 16 & 0.78 & 0.87 & 2 / 7 / 7 \\
    \bottomrule
  \end{tabular}}
\end{table}

\section{Lottie transfer experiment}
\label{sec:supp_lottie}
\paragraph{Setup and results.}
Prior work generates Lottie JSON or vector animation directly~\cite{chen2026lottiegpt,yang2026omnilottie,tseng2024keyframer,liu2024logomotion,wu2024aniclipart}; LottieGPT and OmniLottie are trained on 660K and 2M animations, whereas the experiment here is an agent-only check that the recipe carries over, not a competitor to those models. The motion tree has 16 enumerations with 116 values and an executor of about 475 lines; of 32 seed families, 6 are test-only, and recombination yields 5000 training trees; the core pipeline is about 1100 lines of code. With Opus 5.5 as an agent (no training), we compare writing native Lottie against writing a motion tree compiled by the executor on 20 prompts; the metric is foreground IoU over 30 frames, reported in-distribution / out-of-distribution. Zero-shot, the closed vocabulary does not help (first-round IoU 0.65 vs.\ 0.70 in distribution); after three rounds the gap persists (0.72 vs.\ 0.77). What the tree changes is the search and edit surface: a motion tree has 28--42 semantic parameters versus 280--310 in native Lottie, so with the same fitting budget (400 renders of the same searcher) the motion tree reaches 0.85 / 0.78 against 0.80 / 0.72 (paired difference $+0.057$, 95\% CI $[+0.003, +0.110]$); single-field edits succeed 20/20 versus 15/20, and edit outputs are 3.7--5.3$\times$ shorter (length of one generated program, in characters). The edit references are defined in the tree's semantics; a native oracle is not available (\cref{tab:supp_lottie}).

\begin{table}[h]
  \caption{\textbf{Lottie transfer.} IoU is in-distribution / out-of-distribution; fitting uses the same searcher with 400 renders; length is that of one generated program, in characters.}
  \label{tab:supp_lottie}
  \centering
  \small
  \setlength{\tabcolsep}{2.5pt}
  \resizebox{\linewidth}{!}{\begin{tabular}{@{}lccccc@{}}
    \toprule
     & Round 1 & Round 3 & R3 + fit & Edits & Length \\
    \midrule
    Native Lottie & \textbf{0.70}/\textbf{0.63} & \textbf{0.77}/\textbf{0.70} & 0.80/0.72 & 15/20 & $\sim$7.4k \\
    Motion tree & 0.65/0.58 & 0.72/0.68 & \textbf{0.85}/\textbf{0.78} & \textbf{20}/20 & $\sim$1.4--2k \\
    \bottomrule
  \end{tabular}}
\end{table}

\section{Extended related-work comparison}
\label{sec:supp_related}

\paragraph{ParticleGen.}
ParticleGen~\cite{zhuge2026particlegen} is the closest prior system: a multi-agent pipeline that prompts frontier models to plan emitters, writes a structured JSON that a converter turns into Niagara particle systems, and revises against renders and diagnostics. Item by item: it takes text only (ours: text, optionally with reference frames); it outputs Niagara particle systems (ours: an engine-agnostic tree compiled by deterministic executors for UE, Unity, and Godot, with meshes, fluids, attachment, and screen layers beyond particles); it does not train (ours: the tree is a supervised target and an open 9B model is fine-tuned on 14.1k paired trees); its render feedback is agent-driven (ours: the executor reports every unsupported node, technique, and asset, so feedback also exists without a vision step); and it is evaluated with its own ablations and a small user study (ours: 486 video-only prompts shared by video models, coding agents, native agents, and tree-producing systems). We treat it as prior work; it has released no code or asset library, so the comparison in \cref{tab:compare} is by capability, not by re-running it.

\paragraph{SpeLL.}
SpeLL~\cite{oh2026spell} (UIST~2026, concurrent work) produces editable Unity effects from a text prompt: the prompt is enhanced and turned into a reference image; components are retrieved from a library of 1,502 Asset Store effects decomposed into 18,010 sub-components, 261 meshes, and 217 textures; an LLM proposes an initial 3D layout and activation timing, refined by spatial and temporal objectives; and the result is a parameterized Unity hierarchy (delay, duration, transform, emission, dynamics, texture scrolling, mesh, color). It shares our goal of an editable engine-side output. The differences are the same as for ParticleGen: no training (the frontier model and the asset library set the ceiling), text only, one engine, and evaluation by a 20-designer study on three scenarios against an ablation, a 3D generator, and manual authoring, without an automatic metric or an external system. Its code and library are not released, so we did not reproduce it and \cref{tab:compare} compares by capability. \bench scores video only, so a library-retrieval system of this kind can be entered as it is, without going through our representation. The nearest-training-tree baseline of \cref{tab:bench} is a different kind of retrieval: it returns a whole training tree by description similarity and tests what fine-tuning adds, not component retrieval with layout optimization as in SpeLL.

\paragraph{Effect video generation.}
VFX Creator~\cite{liu2025vfxcreator}, Omni-Effects~\cite{mao2026omnieffects}, VFXMaster~\cite{li2025vfxmaster}, IC-Effect~\cite{li2025iceffect}, RefVFX~\cite{jones2026tuning}, EffectMaker~\cite{yang2026effectmaker}, and EasyVFX~\cite{ma2026easyvfx} condition a video diffusion model on text, a reference image, or a reference effect and output a clip. They cover an open appearance space that our closed vocabulary cannot reach, but the clip cannot be imported into an engine as an editable effect, re-rendered from another camera, or attached to a character at run time. \bench admits such models under the same protocol: they deliver a 3\,s video and are scored with the same checklist and delivery rate (\cref{sec:supp_bench}); their output simply cannot be loaded into an engine.

\paragraph{Aspects shared with effect-video evaluation.}
Benchmarks for effect videos also judge a rendered video, and \bench covers the aspects they rate (\cref{tab:supp_dims}). The effect occurrence rate of Omni-Effects~\cite{mao2026omnieffects} and the occurrence score of VFXMaster~\cite{li2025vfxmaster} ask whether the effect appears at all, which is our presence gate. Instruction following in VEFX-Bench~\cite{gao2026vefxbench} corresponds to checklist accuracy, and edit exclusivity to our exclusivity items, which we report in a separate column. The temporal-control metrics of VFX Creator~\cite{liu2025vfxcreator} correspond to our timing and fade-out items and to the timeline computed from frames. We do not report FVD or FID-VID, because they need a reference set of videos and a text prompt provides none. What \bench adds is granularity: these benchmarks give one score per aspect and video, whereas each of our prompts has about twelve binary items, so a score also tells which part of the requested effect is missing.

\begin{table*}[t]
  \caption{\textbf{Aspects rated by effect-video evaluation and their counterparts in \bench.}}
  \label{tab:supp_dims}
  \centering
  \small
  \setlength{\tabcolsep}{3pt}
  \begin{tabular}{@{}lll@{}}
    \toprule
    Aspect & Effect-video evaluation & \bench \\
    \midrule
    Effect appears & occurrence rate / score~\cite{mao2026omnieffects,li2025vfxmaster} & presence gate \\
    Follows the request & instruction following~\cite{gao2026vefxbench} & checklist accuracy \\
    Nothing unrequested & edit exclusivity~\cite{gao2026vefxbench} & exclusivity items \\
    Timing & temporal control~\cite{liu2025vfxcreator} & timing and fade-out items, frame timeline \\
    Motion and flicker & dynamic degree, flickering~\cite{huang2024vbench} & motion items, flash count from frames \\
    Visual quality & rendering quality~\cite{gao2026vefxbench} & material, integration, readability \\
    Distribution distance & FVD, FID-VID & not used \\
    \bottomrule
  \end{tabular}
\end{table*}

\paragraph{VEFX-Bench and checklist judging.}
VEFX-Bench~\cite{gao2026vefxbench} evaluates instruction-based video editing, with visual effects as one of nine categories, and trains a reward model that scores instruction following, rendering quality, and edit exclusivity on 1--4 scales. \bench differs in task (making an effect from text rather than editing a given video), in output (a 3\,s render under a shared stage, so executors and video models are compared on the same footing), and in scoring (frozen atomic checklist items per prompt, two-step judging, a separate executability measure). DSG~\cite{cho2024davidsonian} and TIFA~\cite{hu2023tifa} introduced atomic questions for images; our items add timing, dissipation, reaction, and exclusivity, and are drafted by a model family that does not judge checklist items.

\section{Limitations and third-party assets}
\label{sec:supp_limits}
\paragraph{Further limitations.}
Image quality is biased by rendering style; test families are few; descriptions are LLM-written, which the checklist constrains; the judges are calibrated only against a 20-rater check, not against large-scale human ratings; transfer beyond game engines is shown on Lottie only, and editing is measured only there; the vocabulary is curated by hand and executors take engineering effort; the model predicts no relation edges, takes material constants and motion parameters from templates, and ignores frame order; \ours trails frontier agents on \bench, although every output compiles and renders and its checklist accuracy is about twice that of the nearest-training-tree baseline (0.17 vs.\ 0.08); its structural metrics are diagnostics rather than measures of visual quality; all descriptions and prompts are Chinese, and cross-lingual generalization is not tested; Opus 5.5 is a participant, while a Claude model drafted the prompts and checklists before human review and Opus 5.5 judges the subjective column; each system is run once per prompt; and numeric leaves are decoded as single samples although their distribution is multimodal (\cref{sec:supp_model}).

\paragraph{Third-party assets.}
The seed trees are our own re-implementations of effects taught in public tutorials, written by hand in the schema. Textures, meshes, and other assets obtained from third parties, including the commercial effect pack of \cref{sec:supp_tutref}, are used only for rendering.

\end{document}